\documentclass{article}
\usepackage[T1]{fontenc}
\usepackage{iclr2027_conference,times}
\usepackage{amsmath,amsthm,mathtools}
\usepackage{newtxmath}
\usepackage{bm}
\usepackage[varqu]{inconsolata}
\usepackage[protrusion=true,expansion=false,final]{microtype}
\usepackage{booktabs}
\usepackage{array,float,tabularx,xcolor}
\usepackage{algpseudocode}
\usepackage{flafter}
\usepackage{needspace}
\definecolor{PaperInk}{HTML}{000000}
\definecolor{PaperRule}{HTML}{8A8A8A}
\definecolor{TargetColor}{HTML}{187C8A}
\definecolor{ReplacementColor}{HTML}{BC593E}
\definecolor{UncertaintyColor}{HTML}{7861AD}
\definecolor{CitationColor}{HTML}{405B84}
\definecolor{CrossRefColor}{HTML}{3D6B7D}
\newcommand{\tarqty}[1]{\textcolor{TargetColor}{#1}}
\newcommand{\repqty}[1]{\textcolor{ReplacementColor}{#1}}
\newcommand{\errqty}[1]{\textcolor{UncertaintyColor}{#1}}
\newcolumntype{L}[1]{>{\raggedright\arraybackslash}p{#1}}
\newcolumntype{Y}{>{\raggedright\arraybackslash}X}
\newcommand{\tablelayout}{\setlength{\tabcolsep}{7pt}\renewcommand{\arraystretch}{1.18}}
\makeatletter
\newcommand{\tablecaptionlayout}{%
  \vspace{4pt}\setlength{\belowcaptionskip}{6pt}%
  \long\def\@makecaption##1##2{%
    \vskip\abovecaptionskip
    {\raggedright\noindent ##1: ##2\par}%
    \vskip\belowcaptionskip}}
\makeatother
\floatstyle{plaintop}
\newfloat{algorithm}{tbp}{loa}
\floatname{algorithm}{Algorithm}
\floatstyle{plain}
\newenvironment{algorithmbody}
  {\par\noindent\hrule height\heavyrulewidth\par\vspace{5pt}\raggedright}
  {\par\vspace{5pt}\hrule height\heavyrulewidth\par}
\algrenewcommand\algorithmicrequire{\textbf{Input:}}
\algrenewcommand\algorithmicensure{\textbf{Output:}}
\algrenewcommand\alglinenumber[1]{\scriptsize #1:}
\makeatletter
\newcommand{\algorithmcaptionlayout}{%
  \setlength{\belowcaptionskip}{6pt}%
  \def\@fs@cfont{\normalfont}%
  \long\def\@fs@capt##1##2{{\raggedright\noindent\@fs@cfont ##1: ##2\par}}}
\makeatother
\usepackage{tikz}
\usetikzlibrary{arrows.meta,positioning}
\usepackage{enumitem}
\usepackage{hyperref}
\usepackage{url}
\hypersetup{colorlinks=true,linkcolor=CrossRefColor,citecolor=CitationColor,urlcolor=CitationColor,
  pdfborder={0 0 0},breaklinks=true,
  pdftitle={Safe to Switch: Target-Covered Off-Policy Evaluation via Policy Replacement},
  pdfauthor={Yanxiao Zhao, Xiaolin Qin}}
\newcommand{\doi}[1]{doi: \href{https://doi.org/#1}{{\urlstyle{rm}\nolinkurl{#1}}}}
\usepackage[capitalize,noabbrev,nameinlink]{cleveref}
\usepackage{xspace}

\newtheorem{theorem}{Theorem}[section]
\newtheorem{lemma}[theorem]{Lemma}
\newtheorem{proposition}[theorem]{Proposition}
\newtheorem{corollary}[theorem]{Corollary}
\theoremstyle{definition}

\newtheorem{assumption}{Assumption}

\theoremstyle{remark}

\crefname{assumption}{Assumption}{Assumptions}
\Crefname{assumption}{Assumption}{Assumptions}
\AddToHook{env/theorem/begin}{\crefalias{section}{theorem}\crefalias{theorem}{theorem}}
\AddToHook{env/lemma/begin}{\crefalias{section}{lemma}\crefalias{theorem}{lemma}}
\AddToHook{env/proposition/begin}{\crefalias{section}{proposition}\crefalias{theorem}{proposition}}
\AddToHook{env/corollary/begin}{\crefalias{section}{corollary}\crefalias{theorem}{corollary}}
\AddToHook{env/definition/begin}{\crefalias{section}{definition}\crefalias{theorem}{definition}}
\AddToHook{env/assumption/begin}{\crefalias{section}{assumption}}
\AddToHook{env/example/begin}{\crefalias{section}{example}\crefalias{theorem}{example}}
\AddToHook{env/remark/begin}{\crefalias{section}{remark}\crefalias{theorem}{remark}}

\newcommand{\cS}{\mathcal S}\newcommand{\cA}{\mathcal A}

\newcommand{\bE}{\mathbb E}\newcommand{\bP}{\mathbb P}\newcommand{\bR}{\mathbb R}

\newcommand{\clip}{\operatorname{clip}}

\newcommand{\norm}[1]{\lVert #1\rVert}

\newcommand{\eps}{\varepsilon}
\newcommand{\bigOt}{\tilde O}

\title{Safe to Switch: Target-Covered Off-Policy\\Evaluation via Policy Replacement}
\author{Yanxiao Zhao \quad Xiaolin Qin\thanks{Corresponding author.}\\
  \normalfont Chengdu Institute of Computer Applications, Chinese Academy of Sciences\\
  \normalfont School of Computer Science and Technology, University of Chinese Academy of Sciences\\
  \normalfont\texttt{\href{mailto:zhaoyanxiao21@mails.ucas.ac.cn}{zhaoyanxiao21@mails.ucas.ac.cn}
  \quad \href{mailto:qinxl2001@126.com}{qinxl2001@126.com}}}
\iclrfinalcopy

\begin{document}
\maketitle

\begin{abstract}
Offline reinforcement learning enables policy learning from existing data
when further interaction is costly or unsafe. However, target occupancy
coverage and linear realizability of the target's action values alone do
not guarantee sample-efficient off-policy evaluation. We show that target
coverage suffices under replacement-policy linear realizability, using safe
partial corrections to logged returns. Replacement policies retain a drawn
logger action or replace it with a fresh target draw, with arbitrary
probabilities across stages, states and drawn actions. At every stage, every
replacement policy's action values must be linear on all state--action pairs
in known features, with uniform feature and parameter norm bounds.
For a fixed target, our estimator achieves error at most $\eps$ with probability
at least $1-\delta$ using $\bigOt(C_eH^6d/\eps^2)$ iid complete trajectories
from one unknown fixed Markov logger, without logger probabilities or model
oracles. Here $C_e$ bounds target-to-logger occupancy ratios, $H$ is the horizon
and $d$ the feature dimension. The sample bound has logarithmic norm dependence
and no state or action cardinality factor. Separate families establish strict
representation and coverage relaxations: replacement-policy values admit a
two-dimensional feature map while all-policy dimension is unbounded, and finite
target coverage coexists with infinite mixture coverage.
The finite-sample guarantee and both separations are formalized in Lean~4.
\end{abstract}

\section{Introduction}\label{sec:intro}
Offline reinforcement learning is useful when experience is available but
further interaction is costly or unsafe \citep{duan2020minimax}.
Off-policy evaluation (OPE) estimates a target policy's return from experience
collected by a behavior policy, or logger, supporting assessment before
deployment \citep{jiang2016doubly}. If the target always takes a right
branch, a lack of data on the left branch need not prevent evaluation.
With function approximation, however, coverage is only part of the question:
the features must also express the values used to turn logged experience
into a target estimate. \citet[Theorem~6]{jia2024offline} show that target-value
realizability and polynomial all-policy concentrability can still require
exponentially many complete trajectories in the horizon $H$ to attain
expected error of order $1/H$. In contrast,
\citet[Theorem~1]{tkachuk2026trajectory} obtain polynomial-sample OPE under
all-policy linear realizability, all-policy coverage and known logger
probabilities. We ask which continuation values must be represented for target
occupancy coverage to suffice when \mbox{the logger is unknown.}

Complete trajectories offer a useful starting point. The return following
a logged state and action has the logger's action value as its conditional
mean, giving a regression problem with an actual policy-value mean.
The difficulty is changing the continuation toward the target while keeping
this property. Fitted Bellman backups can leave the feature span even when
all actual policy values are linear. Bellman completeness guarantees closure
of those backups: \citet[Assumptions~1--2 and Theorem~2]{duan2020minimax}
give finite-sample guarantees with a function class closed under the target
transition operator. We instead construct regression labels whose means
retain a policy interpretation.

Suppose we could add to a logged reward the exact advantage of replacing its
action with a fresh target action under the same future continuation.
In expectation, this would make that decision follow the target.
Adding a fraction of the advantage has an equally simple meaning: replace
the action with that probability and otherwise keep it.
An estimated advantage need not permit this interpretation, since it can
overshoot or have the wrong sign. Our correction takes the point in its
confidence interval closest to zero. When the interval is valid, this
correction lies between zero and the true advantage and hence corresponds
to a partial replacement. An interval containing zero yields no correction.
Different observed actions have different prediction uncertainties, so their
replacement probabilities can differ. Repeating the operation backward along
a trajectory produces a family of logger-to-target replacement policies.
We require every replacement policy's action values at every stage to be
linear on all state--action pairs in known features, with uniform feature
and parameter norm bounds. All-policy realizability implies this condition
with the same norm budget. The algorithm adds numerical corrections to
observed returns; replacement policies interpret their means.
The key distinction is between the policies whose values need representation
and the distributions under which errors are controlled. Replacement
realizability supplies regression means, while target coverage bounds the
uncorrected advantage along the target's path; intermediate policies need not
have covered occupancies.

Our contributions are threefold. \textbf{1) Statistical and computational guarantee.}
Under these conditions, an explicit backward ridge/shrink estimator evaluates
a fixed target with error at most $\eps$ with probability at least $1-\delta$
using $\bigOt(C_eH^6d/\eps^2)$ iid complete trajectories from one unknown
fixed Markov logger (\cref{thm:main,cor:count}). The sample bound has logarithmic
norm dependence and no state or action cardinality factor. The estimator
requires no logger probabilities or model oracles and uses polynomially many
exact real-arithmetic operations (\cref{app:computation}); finite-precision
guarantees remain open.
\textbf{2) Strict relaxations of realizability and coverage.}
One family realizes replacement-policy values with two features at fixed horizon, norms
and target coverage, while the dimension required for all-policy realization
grows without bound (\cref{prop:restrictedseparation}). A separate
all-policy-realizable family has fixed dimension and norm bounds, finite
target coverage and infinite mixture coverage (\cref{prop:f3}).
\textbf{3) Formal verification.}
The finite-sample guarantee and both separations are formalized in Lean~4
under the complete-trajectory \mbox{observation law (\cref{app:formal}).}

\section{From trajectories to replacement policies}\label{sec:setting}\label{sec:mechanism}
\paragraph{Model and observations.}
Consider a finite layered MDP with horizon $H\ge1$, state layers
$\cS_1,\ldots,\cS_{H+1}$, finite nonempty action set $\cA$, and fixed known
initial state $s_1$. At stage $h$, the next state has law
$P_h(\cdot\mid s,a)$ on $\cS_{h+1}$. The reward has an arbitrary Borel law on
$[0,1]$ with mean $r_h(s,a)$. Given the complete past through the current state
and action, reward and next state have this product law. Terminal value is zero.
A policy $\pi=(\pi_h)_{h=1}^H$ is any stochastic memoryless action kernel.
Let $q_h^\pi$, $v_h^\pi$, and $J(\pi)=v_1^\pi(s_1)$ denote its action value,
state value, and \mbox{expected total reward. Write}
\[
\nu_h^\pi(s,a)=\bP_\pi(S_h=s,A_h=a),\qquad
d_h^\pi(s)=\sum_a\nu_h^\pi(s,a).
\]
The target $e$ is known and fixed independently of the data. The dataset contains
$N$ iid complete trajectories
$Z^j=(S_1^j,A_1^j,R_1^j,\ldots,S_H^j,A_H^j,R_H^j,S_{H+1}^j)$ from one
fixed unknown logger $b$. Dependence within each trajectory is retained.
Set $\mu_h=\nu_h^b$.

\subsection{Turning a logged return into a different policy value}
Consider two stages. At the last stage, $r_2(s,a)=q_2^\pi(s,a)$ for every
policy $\pi$. Regressing $R_1+R_2$ at the first stage would learn $q_1^b$,
since the second action follows the logger. To change this continuation,
compare a logged action $a$ at state $s$ with a fresh target action. Write
$\Delta_2(s,a)=\sum_{a'}e_2(a'\mid s)r_2(s,a')-r_2(s,a)$.
Adding this exact advantage to $R_2$ would \mbox{give a target-continuation mean.}

Each complete trajectory records the actual second state and reward.
The first-stage regression can therefore correct the observed suffix,
while averaging over paths retains the MDP's transition law.

A partial correction is useful as well. If $g_2(s,a)=\lambda(s,a)\Delta_2(s,a)$
for $\lambda(s,a)\in[0,1]$, then
\begin{equation}\label{eq:partialreplacement}
r_2(s,a)+\repqty{g_2(s,a)}
=(1-\repqty{\lambda(s,a)})r_2(s,a)
 +\repqty{\lambda(s,a)}\sum_{a'}e_2(a'\mid s)r_2(s,a').
\end{equation}
The right side is the expected reward of keeping the drawn action with
probability $1-\lambda(s,a)$ and redrawing from the target otherwise.
Average over the logger's draw of $a$: the corrected reward now has the
state value of this replacement policy as its mean. Consequently,
$R_1+R_2+g_2(S_2,A_2)$ has its first-stage action value as the regression
mean. The trajectory is still logged data; changing the label changes
which policy its conditional mean represents.

The advantage is unknown, so the estimator must obtain a partial correction
from a confidence interval. Choosing the endpoint closest to zero ensures
that, on a valid interval, the correction has the true advantage's sign and
no larger magnitude. An interval containing zero yields no correction.
For an advantage estimate $m$ with confidence radius $c$, define
\begin{equation}\label{eq:shrink}
\mathsf{s}_H(m,c)=\clip_{[-H,H]}\!\left(
\operatorname{sign}(m)(|m|-\errqty{c})_+\right),
\end{equation}
where $(z)_+=\max\{z,0\}$. The outer clipping restricts the correction
to the possible advantage range.

\begin{figure}[htbp]
\centering
\begin{tikzpicture}[x=0.76cm,y=1cm,>=Latex,font=\small]
\foreach \y/\label in {2/{Positive interval},1/{Contains zero},0/{Negative interval}} {
  \node[anchor=east] at (-4.1,\y) {\label};
  \draw[PaperRule,->] (-3.8,\y)--(4,\y);
  \draw[PaperRule,densely dashed] (0,\y-.25)--(0,\y+.25);
}
\node[below] at (0,-.3) {$0$};
\foreach \y/\lo/\hi/\a/\g in {2/1/3.3/2.7/1,1/-1.6/1.7/.9/0,0/-3.3/-1/-2.5/-1} {
  \draw[UncertaintyColor,line width=1.3pt] (\lo,\y)--(\hi,\y);
  \draw[UncertaintyColor] (\lo,\y-.13)--(\lo,\y+.13) (\hi,\y-.13)--(\hi,\y+.13);
  \fill[PaperInk] (\a,\y) circle (2.4pt);
  \draw[ReplacementColor,fill=white,line width=.9pt] (\g-.07,\y-.08) rectangle (\g+.07,\y+.08);
  \node[above=3pt] at (\a,\y) {$\Delta$};
  \node[below=3pt] at (\g,\y) {$\repqty{g}$};
}

\draw[PaperRule] (-7,-.75)--(4.1,-.75);
\node at (-1.5,-1.12) {Policy interpretation: $\repqty{g}=\lambda\Delta$, $0\le\lambda\le1$};
\node[draw=PaperRule,rounded corners=2pt,align=center,text width=3.1cm,
      minimum height=.8cm] (logged) at (-4,-2.15)
      {Logged action\\$a\sim b(\cdot\mid s)$};
\node[draw=PaperRule,rounded corners=2pt,align=center,text width=3.2cm,
      minimum height=.65cm] (keep) at (3.1,-1.65) {Retain $a$};
\node[draw=TargetColor,rounded corners=2pt,align=center,text width=3.2cm,
      minimum height=.8cm] (replace) at (3.1,-2.85)
      {Redraw from target\\$a'\sim e(\cdot\mid s)$};
\draw[PaperInk,->] (logged.east)--node[above,sloped] {$1-\lambda(s,a)$} (keep.west);
\draw[TargetColor,->] (logged.east)--node[text=PaperInk,below,sloped] {$\lambda(s,a)$} (replace.west);
\node at (-1.5,-3.65) {Both choices use the same future continuation.};
\end{tikzpicture}
\caption{\textbf{From a confidence interval to a replacement policy.}
The correction $g$ (square) is the interval point closest to zero. For a
valid interval, it lies between zero and the true advantage $\Delta$ (circle).
Thus $g=\lambda\Delta$ for a probability $\lambda$ and has the conditional-mean
interpretation shown below. The estimator adds $g$ to its label; the diagram
explains which policy the corrected mean represents.}
\label{fig:shrink}
\end{figure}
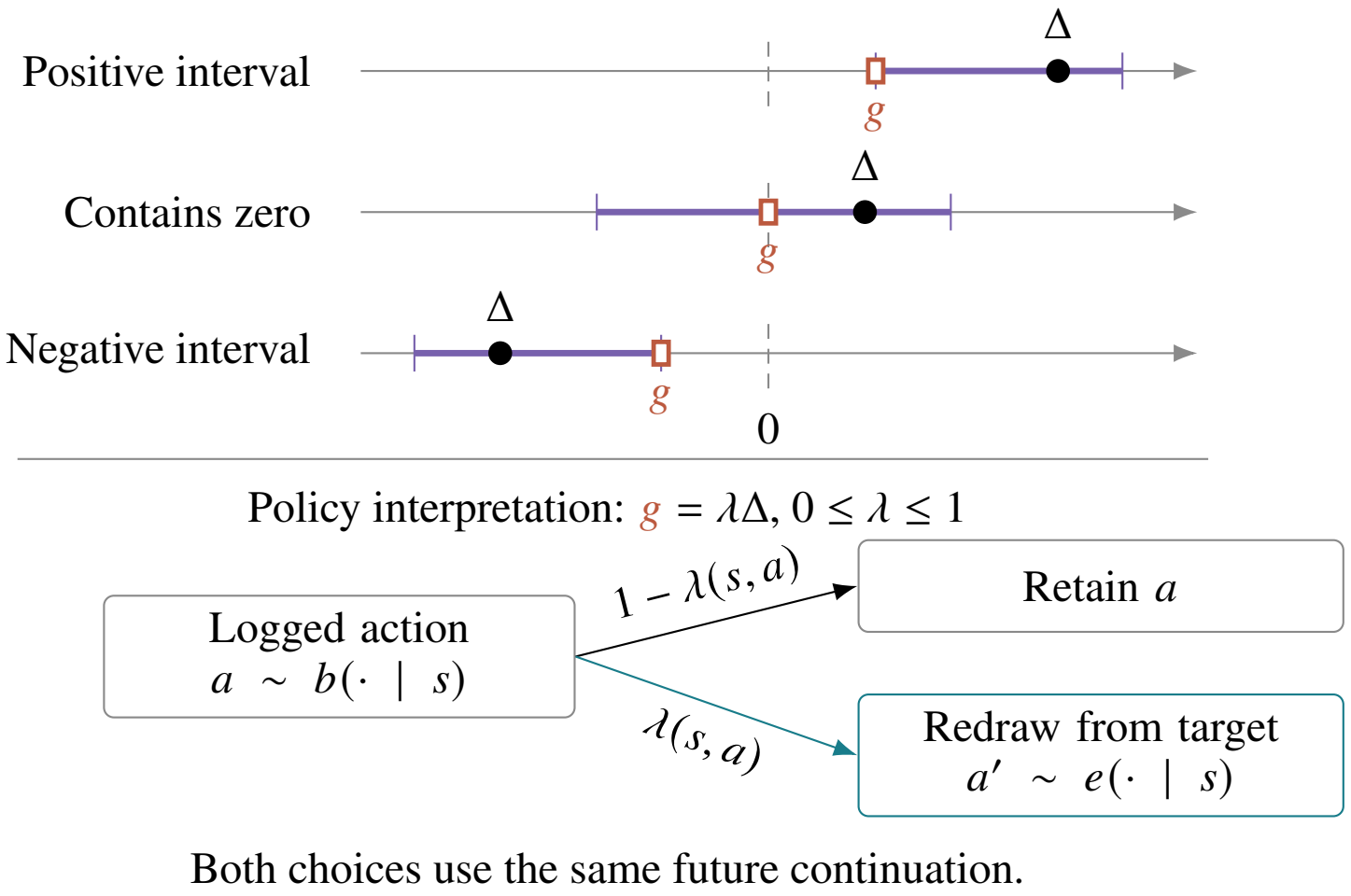

\begin{lemma}[Safe scalar correction]\label{lem:scalar}
If $c\ge0$, $|m-\Delta|\le c$ and $|\Delta|\le H$, then
$g=\mathsf{s}_H(m,c)$ satisfies $g=\lambda\Delta$ for some $\lambda\in[0,1]$
and $|\Delta-g|\le2c$.
\end{lemma}
The lemma preserves a policy interpretation while controlling the uncorrected
advantage through statistical uncertainty. Here, ``safe'' refers to that
interpretation, not a guarantee of policy improvement or safe deployment.
Negative advantages follow the same rule, moving
the conditional mean downward when replacing the action would reduce its
value. \Cref{fig:shrink} illustrates the three interval configurations;
the proof is in \cref{app:interpolation}.

The fitted predictions serve to determine how much advantage can be
corrected. The regression label still starts with observed rewards. On valid
intervals, the added amount has a policy interpretation through
\cref{eq:partialreplacement}, even though the fitted function has sampling
error. Consequently, the next regression mean is an actual policy value.
This is the property that lets policy-value realizability support the
recursion without assuming closure under arbitrary fitted Bellman backups.
The three-stage example in \cref{app:fqe} exhibits bias in both return averaging
and population minimum-norm FQE despite all-policy realizability and target
coverage. It concerns that specified FQE rule and is outside the Lean certificate.

\paragraph{Why the drawn action matters.}
At a last-stage state, suppose the three action reward means are
$(0,1/2,1)$, the logger is uniform and the target chooses action three.
For illustration, valid confidence intervals may yield corrections
$(1/2,0,0)$: the first action's advantage is confidently positive, while
the second action's interval contains zero. These corrections correspond
to replacing half the draws of action one with action three and retaining
action two. The resulting action distribution is $(1/6,1/3,1/2)$, with
mean reward $2/3$, between the logger value $1/2$ and target value one.
A statewise mixture $(1-t)b+te$ cannot produce this distribution, since it
assigns equal probabilities to actions one and two. Allowing the replacement
to depend on the drawn action is therefore part \mbox{of the correction mechanism.}

\subsection{The policy class induced by partial replacements}
The same interpretation extends backward through any number of stages.
Fix a continuation $\rho$ already constructed at later stages. Replace
$r_2$ in \cref{eq:partialreplacement} by $q_h^\rho$: the advantage is now
$\Delta_h^{\rho,e}(s,a)=\sum_{a'}e_h(a'\mid s)q_h^\rho(s,a')-q_h^\rho(s,a)$.
It compares a logger action and a target action with the \emph{same} future
policy. A partial correction changes the current action kernel while
preserving that continuation. Repeating the step gives the following class.

For any array $\lambda_h(s,a)\in[0,1]$, define
\begin{equation}\label{eq:replacementclass}
T_{b,e}(\lambda)_h(a'\mid s)
=\sum_a b_h(a\mid s)
 \bigl[(1-\lambda_h(s,a))\mathbf1\{a'=a\}
                 +\lambda_h(s,a)e_h(a'\mid s)\bigr].
\end{equation}
Let $\mathcal R(b,e)=\{T_{b,e}(\lambda):0\le\lambda\le1\}$.
These are stochastic memoryless policies, with weights varying freely
across stages, states and actions. The zero and unit arrays give $b$ and $e$;
action-dependent arrays include the three-action example. The class is
closed under splicing stages and \mbox{is defined before sampling.}

With three stages, first fit the last reward and construct $g_3$.
For this interpretation, fix corrections that are fractions of their true
continuation advantages. The stage-two label $R_2+R_3+g_3(S_3,A_3)$ has the action value of
the stage-three replacement as its mean. Comparing stage-two actions under
this continuation gives $g_2$; the first-stage label is the complete return
plus $g_2+g_3$ at the observed future pairs. Each step changes one action
kernel, retaining the later replacements within $\mathcal R(b,e)$.

Changing the stage-$h$ kernel does not change $q_h^\rho$, because an action
value holds the current action fixed. Thus a stage-$h$ correction enters
only \emph{earlier} regressions, whose labels correct the future actions.
Conditional expectation along the complete logged suffix gives the invariant.

\begin{lemma}[Corrected suffix mean]\label{lem:mean}
Fix a suffix policy $\rho=T_{b,e}(\lambda)$ and corrections
$g_t=\lambda_t\Delta_t^{\rho,e}$ for every $t>h$, all using this same $\rho$.
Then
\begin{equation}\label{eq:mean}
\bE_{b}\!\Biggl[\underbrace{\sum_{t=h}^H R_t}_{\text{\normalfont observed suffix}}
 +\underbrace{\repqty{\sum_{t=h+1}^H g_t(S_t,A_t)}}_{\text{\normalfont future corrections}}
                  \,\Biggm|\,S_h,A_h\Biggr]
=\repqty{q_h^\rho(S_h,A_h)}\quad\text{almost surely}.
\end{equation}
\end{lemma}
For fixed safe corrections, each regression mean is thus a replacement
policy's action value in the original MDP. In the estimator, the proposed
corrections depend on the data: an estimated advantage
may permit a large correction at one pair while uncertainty leaves another
close to the logger. Earlier regressions must represent every safe continuation
these corrections can induce.

A common feature map and parameter budget must handle all these choices.
Requiring every replacement value to be linear supplies a witness for each
fixed safe continuation. The witness may vary, while the features and norm
budget stay fixed. This motivates the following population assumption;
\cref{sec:analysis} handles learned corrections and invalid intervals through
an auxiliary recursion before applying the fixed-policy identity.

\begin{assumption}[Replacement-policy linear realizability]\label{ass:real}\label{ass:restricted}
A known feature map $\phi_h:\cS_h\times\cA\to\bR^d$, $d\ge1$, has
$\norm{\phi_h(s,a)}_2\le L_\phi$ for public bounds $L_\phi,L_\theta\ge0$.
For every $\rho\in\mathcal R(b,e)$ and
stage $h\le H$, there exists $\theta_h^\rho$ such that
\[
q_h^\rho(s,a)=\phi_h(s,a)^\top\theta_h^\rho
\quad\text{for every }(s,a)\in\cS_h\times\cA,
\qquad \norm{\theta_h^\rho}_2\le L_\theta.
\]
\end{assumption}
Only the continuation policy is restricted; the representation still holds
at every valid current state--action pair, including unlogged actions.
All-policy realizability with the same norm budget implies this assumption.
Realizing only the logger and target does not imply it (\cref{app:endpoints}).

At the root, averaging $q_1^\rho(s_1,\cdot)$ under the known target chooses
the target's first action exactly. Only the future decisions remain partially
replaced. This explains why the estimator constructs corrections for stages
two through $H$, but outputs a target-action average at stage one.

The learner computes the corrections, not the probabilities $\lambda$ or the
policies $\rho$. The logger probabilities in \cref{eq:replacementclass}
enter through the distribution of the observed actions, so computing the
labels requires no knowledge of $b$.

\begin{assumption}[Target coverage]\label{ass:cov}
A public finite bound $C_e\ge1$ satisfies
$\nu_h^e(s,a)\le C_e\mu_h(s,a)$ \mbox{for every decision-layer pair.}
\end{assumption}
Equivalently, the maximum target occupancy ratio is at most $C_e$.\footnote{We use
the conventions $0/0=0$ and $x/0=\infty$ for $x>0$.}
Summing over actions gives $d_h^e\le C_e d_h^b$. Only the target occupancy is required
to be covered.

The learner receives trajectories, $s_1$, features, target probabilities and
bounds $(H,d,L_\phi,L_\theta,C_e)$. It can sum over the finite action set at
observed states. It receives no dynamics, reward law, behavior probabilities,
occupancy ratios, policy witness or optimization oracle. Computation is in
exact real arithmetic and may depend on $|\cA|$ even though the sample count
does not.

\section{Estimator and guarantee}\label{sec:estimator}
\Cref{alg:ope} implements this construction using ridge regression and
feature-dependent confidence widths. Each fit estimates the continuation
formed by the later corrections; a target-action average then determines
the next correction or, at the root, the final output.

\begin{table}[!ht]
\centering\tablecaptionlayout
\caption{\textbf{Complete-trajectory OPE guarantees.} The second row isolates
the improvement under all-policy realizability; the third also relaxes the
representation assumption. \mbox{Our sample counts have logarithmic norm dependence.}}
\label{tab:comparison}
\begingroup\tablelayout
\begin{tabularx}{\linewidth}{@{}L{.20\linewidth}L{.20\linewidth}L{.14\linewidth}YL{.09\linewidth}@{}}
\toprule
\textbf{Result} & \textbf{Policies realized} & \textbf{Coverage} & \textbf{Count, up to logs} & \textbf{Knows $b$} \\
\midrule
\citet{tkachuk2026trajectory}, Thm.~1 & All policies & $C_{\rm all}$
& $C_{\rm all}^5H^7d^3/\eps^2$ & Yes \\
\addlinespace[4pt]
\Cref{cor:supportreal} & All policies & $C_e$ & $C_eH^6d/\eps^2$ & No \\
\addlinespace[4pt]
\Cref{cor:count} & Replacements & $C_e$ & $C_eH^6d/\eps^2$ & No \\
\bottomrule
\end{tabularx}\endgroup
\end{table}
Setting $C_e\le C_{\rm all}$ gives a direct comparison under the baseline
assumptions. The main theorem also admits coverage distributions and
representations outside that model class, as \cref{sec:examples} shows.

To keep norm dependence explicit, use the normalized features and bound
\begin{equation}\label{eq:normalize}
F=\max\{1,L_\phi\},\qquad B=\max\{1,FL_\theta\},\qquad
\psi_h=B\phi_h/F.
\end{equation}
Then $\norm{\psi_h}_2\le B$ and every replacement policy has a parameter of norm
at most one. The normalization lets us use a common regression rule across norm budgets;
its effect on the \mbox{sample count is logarithmic.}\footnote{Details, including zero norm
bounds, are in \cref{app:public}.}

Divide a fixed prefix of the data into $H$ independent blocks $D_H,D_{H-1},\ldots,D_1$,
each containing $n$ complete trajectories. Stage $h$ uses only block $D_h$
for fitting. The split makes each regression independent of the fits used to construct
its labels. For confidence $0<\delta<1$, the radius is
\begin{equation}\label{eq:beta}
\beta=H+3H\sqrt{2H\log(8nH^2/\delta)}.
\end{equation}
For a positive definite $V$, write $\norm{x}_{V^{-1}}=\sqrt{x^\top V^{-1}x}$.
\begin{algorithm}[!t]
\algorithmcaptionlayout
\caption{\textbf{Safe to Switch: backward regression with safe corrections}}
\label{alg:ope}
\begin{algorithmbody}
\begin{algorithmic}[1]
\Require Independent blocks $D_h=(Z^{h,j})_{j=1}^n$ of complete trajectories; normalized
features $\psi$; target $e$; initial state $s_1$; radius $\beta$ from \cref{eq:beta}.
\Ensure Estimate $\widehat J$ of the target return.
\For{$h=H,H-1,\ldots,1$}
  \State $\psi_h^j\gets\psi_h(S_h^{h,j},A_h^{h,j})$ for $j=1,\ldots,n$ in block $D_h$
    \Comment{\textit{Build labels}}
  \State $Y_h^j\gets\displaystyle\sum_{t=h}^H R_t^{h,j}+
    \repqty{\sum_{t=h+1}^H g_t(S_t^{h,j},A_t^{h,j})}$ for $j=1,\ldots,n$
  \vspace{3pt}
  \State $V_h\gets I+\displaystyle\sum_{j=1}^n\psi_h^j(\psi_h^j)^\top$
    \Comment{\textit{Fit values and widths}}
  \State $\widehat\theta_h\gets V_h^{-1}\displaystyle\sum_{j=1}^n\psi_h^jY_h^j$
  \State Define $\widehat q_h(s,a)\gets
    \clip_{[0,H]}(\psi_h(s,a)^\top\widehat\theta_h)$
  \State Define $w_h(s,a)\gets\min\{1,\norm{\psi_h(s,a)}_{V_h^{-1}}\}$
  \vspace{3pt}
  \State Define $\widehat q_h^e(s)\gets\displaystyle\sum_a e_h(a\mid s)\widehat q_h(s,a)$
    \Comment{\textit{Target averages and corrections}}
  \State Define $\bar w_h^e(s)\gets\displaystyle\sum_a e_h(a\mid s)w_h(s,a)$
  \If{$h\ge2$}
    \State Define $\repqty{g_h(s,a)}\gets\mathsf{s}_H\!\left(
      \widehat q_h^e(s)-\widehat q_h(s,a),
      \errqty{\beta[\bar w_h^e(s)+w_h(s,a)]}\right)$
  \EndIf
\EndFor
\State \Return $\widehat q_1^e(s_1)$
\end{algorithmic}
\end{algorithmbody}
\end{algorithm}

Corrections are stored as functions of their fitted vector and design. They need
only be evaluated at states occurring in earlier-stage blocks; there is no
enumeration of the state space. Empty sums at $h=H$ are zero, so the first
regression uses terminal rewards. Actionwise clipping keeps predictions and the output in $[0,H]$ on every
dataset. The confidence widths reflect what each block has learned about the
queried feature directions. Wide intervals produce no correction; narrow
intervals permit a larger adjustment toward the target continuation.
At fixed $n$, the algorithm does not use $C_e$; coverage determines the
accuracy guarantee and the sample budget.

The two terms in a correction's width reflect its two predictions: the
value of the observed action and the target-weighted action value at the
same state. Averaging the latter widths with the target probabilities lets
rare target actions contribute in proportion to their probability. Both
predictions use the same fitted continuation, which incorporates all later
corrections. The safe-correction lemma bounds the advantage left uncorrected,
the local source of target-value error.

\Needspace{8\baselineskip}
\begin{theorem}[Trajectory evaluation under target coverage]\label{thm:main}
Under \cref{ass:real,ass:cov}, for any $n\ge1$, \cref{alg:ope} uses
$Hn$ complete trajectories and satisfies, with probability at least
$1-\delta$,
\begin{equation}\label{eq:error}
|\widehat J-J(e)|\le
(4H-3)\beta\sqrt{\frac{4C_e}{n}
                  \left[d\log(1+nB^2/d)+\log(2H/\delta)\right]}.
\end{equation}
For fixed public inputs, the estimator is a total measurable function of observations,
uniform over compatible MDPs, bounded Borel reward laws, and loggers.
\end{theorem}

\Needspace{12\baselineskip}
\begin{corollary}[Explicit public sample count]\label{cor:count}
For $0<\eps\le H$, the explicit prescription in \cref{eq:count} defines
$N_\star=Hn_\star$ using only $(H,d,B,C_e,\eps,\delta)$.
For every supplied count $N\ge N_\star$, applying \cref{alg:ope} to the fixed
$N_\star$-trajectory prefix gives $|\widehat J-J(e)|\le\eps$ with probability
\mbox{at least $1-\delta$. In particular,}
\begin{equation}\label{eq:rate}
N_\star=\bigOt\!\left(
\frac{C_eH^6d}{\eps^2}\right).
\end{equation}
The tilde suppresses only logarithms in the displayed public parameters and
$1/\delta$. All constants and rounding are specified in \cref{app:count}.
\end{corollary}

\begin{corollary}[Familiar sufficient conditions]\label{cor:supportreal}
The same guarantee holds if every stochastic policy supported on
$U_h(s)=\operatorname{supp}b_h(\cdot\mid s)\cup
\operatorname{supp}e_h(\cdot\mid s)$ has the global representation and norm
bound of \cref{ass:real}. In particular, all-policy realizability suffices.
No support set or behavior probability is an estimator input.
\end{corollary}
A replacement never produces an action outside $U$, so the support condition
suffices and is convenient for verifying model examples.

\section{Why only target coverage is needed}\label{sec:analysis}
The proof uses the policy interpretation to identify each regression mean,
then bounds the advantage left uncorrected along the target's path.
An auxiliary recursion makes the first step valid before confidence events
are invoked. Full proofs are in \cref{app:concentration,app:induction}.

\subsection{A realizable regression on every dataset}
A regression confidence bound requires a realizable conditional mean.
Yet later corrections help form that mean, and their interpretation so far
has relied on valid confidence intervals. Simply conditioning on all
intervals being valid would change the sampling law used by the next
regression. We resolve this dependence by giving the construction a
policy interpretation even on datasets where a proposed interval fails.

The public rule computes $g_h$. On the same blocks, an auxiliary recursion
builds labels from its own later corrections, fits the same ridge regression
and proposes $\widetilde g_h$. It forms the analysis-only correction $g_h^*$
by projecting the proposal onto the segment from zero to the exact
continuation advantage:
\begin{equation}\label{eq:projection}
g_h^*(s,a)=\operatorname{proj}_{[\min(0,\Delta_h(s,a)),\max(0,\Delta_h(s,a))]}
                         \widetilde g_h(s,a).
\end{equation}
Here $\rho^{>h}$ is the policy after processing the later blocks and
$\Delta_h=\Delta_h^{\rho^{>h},e}$. Projection ensures a partial replacement on every dataset.

Writing $\mathcal F_{>h}=\sigma(D_{h+1},\ldots,D_H)$, \cref{lem:mean} gives
\[
\bE_{b}[Y_h^*\mid S_h,A_h,\mathcal F_{>h}]
=q_h^{\rho^{>h}}(S_h,A_h).
\]
Thus fixing the later blocks fixes a realizable regression mean, before any
confidence event. Unknown advantages enter only this proof construction.

Subtracting continuation values decomposes each centered corrected suffix
into at most $H$ martingale increments, each bounded by $3H$, giving variance
proxy $9H^3$ (\cref{app:mgf}). Conditioning on the trajectory's past handles
within-trajectory dependence; independence is used between trajectories
and between blocks.

\subsection{Agreement where the estimator uses a correction}
To connect the auxiliary process to the estimator, observe that a stage-$h$
correction enters earlier regressions only at their observed stage-$h$ pairs.
Those queries are independent of the stage-$h$ block and its auxiliary suffix.
We can therefore control the advantage interval at each such query using a
scalar prediction bound. On a valid interval, \cref{lem:scalar} says the
proposal already lies in the safe segment, so the projection changes nothing.

Across all earlier blocks there are at most $nH(H-1)/2$ queries. A union bound
over them costs only a logarithm of the sample size and horizon. Backward
induction then equates the two outputs: their terminal labels are identical;
agreement of later corrections at queried pairs equates each preceding
block's labels, fits and eventual root prediction. No agreement is needed
at states that \mbox{never enter these labels.}

Standard ellipsoidal confidence controls every prediction direction at once,
adding a dimension factor to the squared radius. Scalar confidence at
independent queries avoids this extra factor. A width-weighted exponential bound controls
target-action averages directly (\cref{app:ridge}), avoiding a union bound
over target actions.

\subsection{Transfer under target-weighted distributions}
Return to the two-stage example and suppose for the moment that the root
regression is exact. At a second-stage state, the gap between the target
value and the replacement value is the logger average of
$\Delta_2(s,a)-g_2(s,a)$. The root target action reaches that state according
to $d_2^e$, so the return error averages this gap over target states.
It never averages over the states visited by the replacement policy itself.
For the auxiliary replacement policy $\rho$ with $\rho_1=e_1$, the same
decomposition gives
\begin{equation}\label{eq:performance}
J(e)-J(\rho)=\sum_{h=2}^H
\bE_{S_h\sim\tarqty{d_h^e},\,A_h\sim b_h(\cdot\mid S_h)}
  [\repqty{\Delta_h(S_h,A_h)-g_h^*(S_h,A_h)}].
\end{equation}
\Cref{app:transfer} derives this identity by telescoping the Bellman recursion.
After coupling, the estimator's error consists of this policy gap and the
root prediction error. An advantage compares a target action with a logger
action at the same target state, so only two joint distributions enter the
bound. Both are dominated by the logging occupancy:
\begin{equation}\label{eq:two-distributions}
\tarqty{d_h^e(s)}e_h(a\mid s)\le C_e\mu_h(s,a),\qquad
\tarqty{d_h^e(s)}b_h(a\mid s)\le C_e\mu_h(s,a).
\end{equation}
The first inequality is target coverage itself; the second follows by summing
that assumption over actions before multiplying by the logger probability.
A replacement may visit poorly covered pairs, yet corrected logged suffixes
still provide its action-value means. Error transfer uses only the two
target-weighted distributions above, separating the policies that need
representation from \mbox{those that need coverage.}

To complete the bound, the expected squared capped leverage under $\mu_h$
is of order $d/n$, up to logarithms. Coverage and Cauchy--Schwarz turn this
into a target-weighted width of order $\sqrt{C_ed/n}$. This argument requires
no inverse of a population covariance matrix and no positive lower bound on
its eigenvalues. Combining the widths with scalar confidence bounds the
uncorrected advantages and proves \cref{thm:main}.

The $H^6$ factor comes from the $H^3$ noise proxy, squaring a sum over $H$
stages, and allocating $H$ independent blocks. Linear dimension dependence
comes from combining integrated leverage's $d/n$ with a scalar radius that
has no dimension factor; query confidence adds only logarithms. These are
sufficient dependencies; their joint optimality remains open.

\section{What the assumptions allow}\label{sec:examples}
The replacement condition follows from familiar model structure.
Two separate families then show that restricting representation and coverage
can each change which \mbox{problems the theorem covers.}

\paragraph{A structural sufficient condition.}
Linear MDPs in the supplied features satisfy all-policy realizability.
State aggregation gives a further sufficient condition: suppose rewards and
next-block probabilities factor linearly through those features, with
bounded reward and transition factors. Within each block containing multiple
states, suppose all actions used by the logger or target anywhere in that
block have the same reward mean and next-block distribution. Their values
then agree for every supported continuation, even when replacement
probabilities vary across the concrete states. This gives support and
replacement realizability; singleton blocks require no action equivalence.
Transitions within a destination block may still differ, allowing concrete
transition rank to exceed the feature dimension.
\Cref{prop:structure} states the precise condition and norm bound.
It applies to the two-feature family below. Relations to low-rank MDPs,
Bellman completeness and Bellman rank are developed in
\cref{app:structuralrelations}.

\subsection{Two features can suffice when all-policy dimension diverges}
\begin{proposition}[Strict representation separation]\label{prop:restrictedseparation}
For every $m\ge3$ and $u\in[1/4,1/2]$, there is an instance satisfying
the support condition in \cref{cor:supportreal} with $H=d=2$, $L_\phi=1$,
$L_\theta=2$, $C_e=4$ and $J(e)=u$. The features and target are independent
of $u$. Every feature map representing all policies' action values has
dimension at least $m$. For the supplied map, failure occurs on logged
current pairs, for every parameter norm bound.
\end{proposition}
Positive root action $i$ leads to branch $x_i$. Every logger- or target-supported
continuation has reward mean $u$ at each branch, so two features represent
their values and the known root reward offsets. An unrestricted policy can
instead take an unlogged action at any one branch, changing just the
corresponding root value by $1-u$. The $m$ independent changes force
all-policy dimension at least $m$. The logger return is $u+1/8$, so merely
averaging logged returns does not recover $J(e)$. The complete construction
and rank proof are in \cref{app:restrictedseparation}.

The representation gap uses missing logger support. With full support,
replacement realizability recovers all-policy representation in the same
features, potentially at a larger parameter norm budget
\mbox{(\cref{prop:fullsupport,app:normboundary}).}

\subsection{Target coverage can coexist with infinite mixture coverage}
Let $C_{\rm mix}$ be the largest occupancy ratio over statewise mixtures of
the logger and target. Always $C_e\le C_{\rm mix}\le C_{\rm all}$.
A mixture can follow the logger into a branch the target never visits,
then take the target's actions there. Target coverage need not cover these
combinations.

\begin{proposition}[Coverage separation without Bellman completeness]\label{prop:f3}
For every $m\ge2$, $p\in[0,1/2]$ and $u\in[1/4,1/2]$, there is a finite
MDP with $H=d=3$, feature and all-policy parameter norms at most one, and
$J(e)=u$, such that $C_e=4$, while $C_{\rm mix}=2/p$ for $p>0$ and
$C_{\rm mix}=\infty$ for $p=0$. Bellman completeness fails for the target
operator in the supplied feature class.
The sample count in \cref{cor:count} is \mbox{independent of $m,p,u$.}
\end{proposition}
In this family the target takes a right branch. The logger also enters a
left branch, where it takes a particular action with probability $p$;
a mixture can take that action always. Its ratio grows as $2/p$ while the
target's ratio stays four. The features represent all actual policy values,
but arbitrary linear continuations can distinguish successors with the
same true value and thereby break Bellman closure. \Cref{app:f3} gives the
model and proof.

\section{Related work and discussion}\label{sec:related}
\paragraph{Trajectories and policy-value realizability.}
\citet{tkachuk2024trajectory,tkachuk2026trajectory} use complete trajectories
and all-policy realizability, building on the skipping constructions of
\citet{weisz2023online}. Our partial replacements preserve policy-value
means through corrected returns; \cref{tab:comparison} gives the direct
OPE comparison. The lower bounds of \citet{jia2024offline} use target-only
realizability, and those of \citet{foster2022offline} use non-trajectory data.
These settings leave open the combination studied here.

\paragraph{Feature-dynamics coverage.}
\citet{amortila2026unifying} analyze discounted LSTDQ under target-only
realizability using iid transition tuples. Their feature-dynamics coefficient
measures propagation through a compressed model. Under target Bellman
completeness, their Proposition~5 identifies it with true feature-occupancy
energy, and target domination gives $C_{\rm FD}\le C_e$. Without completeness,
our separating family has fixed dimension, all-policy norm bounds and
$C_e=4$, yet $C_{\rm FD}$ diverges with both population matrices invertible
(\cref{app:fdcomparison}). Compression propagates mass into a rare branch
the target never visits. \citet{duan2020minimax} use stronger closure
structure; \citet{perdomo2023sharp} characterize linear estimators, whereas
our corrections depend nonlinearly on the data.

\paragraph{Weight learning and corrected returns.}
Single-policy coverage also appears in weight-learning and primal-dual
methods with additional weight or value-class conditions
\citep{uehara2020minimax,zhan2022offline,ozdaglar2023revisiting}.
Q-MMR \citep[Theorem~1]{li2026qmmr} gives a trajectory-based certificate
under target realizability using empirical matching losses and learned weight
norms. Its population bound (Corollary~10) assumes bounded generalized
leverage and exact minimization, and depends on projected dynamics and
population weight norms. Our rate follows from replacement realizability
and target occupancy coverage through actual-policy regression means.
Sequential doubly robust OPE corrects trajectory
returns using importance ratios \citep[Eq.~(10)]{jiang2016doubly}.
Our corrections instead interpolate between policy continuations,
with target coverage controlling \mbox{the advantage left uncorrected.}

\paragraph{Scope and further questions.}
Implementation costs and sample calibration are in
\cref{app:computation,app:calibration}. The closed-form counts certify statistical
learnability under the stated assumptions, with a conservative radius.
\Cref{prop:splitradius} separates its deterministic and noise widths; the
rules built on it in \cref{app:numerical} are accurate only empirically. Sharp horizon
dependence and a matching joint rate remain open (\cref{app:benchmarks}). Reusing trajectories
across stages may save the factor $H$ paid by independent blocks, but requires
a new dependence analysis for fitted \mbox{corrections and regression labels.}

\label{page:main-end}
\clearpage
\section*{Reproducibility statement}
\Cref{sec:setting,sec:estimator} specify the observation model, assumptions and
public estimator. Complete proofs and boundary constructions appear in
\cref{app:concentration,app:induction,app:count,app:families,app:restricted,app:benchmarks,app:fdcomparison}.
The Lean code includes verification scripts and numerical diagnostics;
the code documentation records the dependency versions, the verification
procedure, and the protocols, seeds and commands for \cref{app:numerical}. \Cref{app:formal} gives the formal correspondence and verification scope.

\section*{AI use statement}
We used AI tools to assist with drafting and revising the manuscript, including
improving the clarity, organization, and consistency of the exposition.
GPT6-Astra, Fable5.1, and GLM5.3 assisted with developing and refining the Lean
formalization of the proofs. The authors take responsibility for the final
manuscript and the Lean code.

\bibliographystyle{iclr2027_conference}
\begingroup
\let\tailbibitem\bibitem
\renewcommand{\bibitem}[2][]{%
  \tailbibitem[#1]{#2}%
  \setlength{\parfillskip}{0pt plus 0.25\linewidth}%
  \spaceskip=0pt\relax\looseness=0
  \def\tailbibkey{#2}\def\tailcompactkey{uehara2020minimax}%
  \ifx\tailbibkey\tailcompactkey
    \spaceskip=0.245em plus 0.12em minus 0.14em\relax
    \looseness=-1
  \fi
  \def\tailcompactkey{amortila2026unifying}%
  \ifx\tailbibkey\tailcompactkey
    \spaceskip=0.245em plus 0.12em minus 0.14em\relax
    \looseness=-1
  \fi}
\bibliography{references}
\endgroup

\newpage
\appendix
\pdfbookmark[0]{Appendix contents}{appendix.contents}
\section*{Appendix contents}
Read A--C for the main theorem. D groups the two core separation proofs and
further examples; E gives structural conditions and representation boundaries.
F records formal verification, G statistical benchmarks, H feature-dynamics
comparisons, and I the numerical study.

\begingroup
\setlength{\parskip}{3.5pt}
\newcommand{\contentsrow}[2]{%
  \par\noindent\hyperref[#2]{\hspace*{#1}%
  \makebox[2.6em][l]{\ref*{#2}}\nameref*{#2}%
  \nobreak\hspace{0.7em}\leaders\hbox{\kern.25em\textcolor{PaperRule}{.}\kern.25em}\hfill
  \nobreak\hspace{0.7em}\makebox[1.5em][r]{\textcolor{PaperInk}{\pageref*{#2}}}}\par}
\newcommand{\contentssection}[1]{\addvspace{4pt}{\bfseries\contentsrow{0pt}{#1}}}
\newcommand{\contentssubsection}[1]{\contentsrow{1.3em}{#1}}

\contentssection{app:concentration}
\contentssubsection{app:interpolation}
\contentssubsection{app:law}
\contentssubsection{app:mgf}
\contentssubsection{app:ridge}
\contentssubsection{app:splitradius}
\contentssubsection{app:leverage}
\contentssection{app:induction}
\contentssubsection{app:events}
\contentssubsection{app:transfer}
\contentssection{app:count}
\contentssubsection{app:inversion}
\contentssubsection{app:calibration}
\contentssubsection{app:directcount}
\contentssubsection{app:public}
\contentssubsection{app:computation}
\contentssection{app:families}
\contentssubsection{app:restrictedseparation}
\contentssubsection{app:f3}
\contentssubsection{app:obstruction}
\contentssubsection{app:fqe}
\contentssection{app:restricted}
\contentssubsection{app:restrictedtheorem}
\contentssubsection{app:structure}
\contentssubsection{app:structuralrelations}
\contentssubsection{app:restrictedboundary}
\contentssubsection{app:normboundary}
\contentssubsection{app:endpoints}
\contentssubsection{app:deterministic}
\contentssection{app:formal}
\contentssubsection{app:leanmap}
\contentssubsection{app:artifact}
\contentssection{app:benchmarks}
\contentssection{app:fdcomparison}
\contentssection{app:numerical}
\endgroup

\clearpage
\raggedbottom
\allowdisplaybreaks[1]
\setlength{\jot}{4pt}
\newcommand{\proofstep}[1]{\par\medskip\Needspace{3\baselineskip}\noindent\textbf{#1.}\enspace\ignorespaces}
\section{Trajectory law and regression concentration}\label{app:concentration}
This appendix proves the two single-block probability bounds used by
\cref{thm:main}. The next appendix assembles them along the auxiliary backward
recursion. All probabilities are \mbox{over complete reward-inclusive trajectories.}

For the probability calculations, use
$\ell=\log(2H/\delta)$, $\alpha=\delta/(4nH^2)$ and
$\sigma_H=3H\sqrt H$. Thus the radius in \cref{eq:beta} equals
$H+\sigma_H\sqrt{2\log(2/\alpha)}$.

\subsection{Safe interpolation and replacement identities}\label{app:interpolation}
\begin{proof}[Proof of \cref{lem:scalar}]
If $|m|\le c$, then $g=0$ and $|\Delta|\le|\Delta-m|+|m|\le2c$.
If $m>c$, then $0<m-c\le\Delta\le m+c$, so $g=m-c$ lies between zero and
$\Delta$ and leaves error at most $2c$. For $m<-c$ the signs reverse.
In the latter two cases $|g|\le|\Delta|\le H$, so clipping has no effect.
\end{proof}

Fix an already constructed suffix policy $\rho$ after stage $h$, and put
\begin{equation}\label{eq:advantage}
\Delta_h^{\rho,e}(s,a)=\sum_{a'}e_h(a'\mid s)q_h^\rho(s,a')-q_h^\rho(s,a).
\end{equation}
Write $\Delta_h=\Delta_h^{\rho,e}$ when the continuation is fixed.
If $g_h=\lambda_h\Delta_h$ with weights in $[0,1]$, define \mbox{the current kernel by}
\begin{equation}\label{eq:policy}
\rho_h(a'\mid s)=\sum_a b_h(a\mid s)
\left[\lambda_h(s,a)e_h(a'\mid s)
 +(1-\lambda_h(s,a))\mathbf1\{a'=a\}\right].
\end{equation}
Summing its action values gives
\begin{equation}\label{eq:corrected}
v_h^\rho(s)=\sum_a b_h(a\mid s)[q_h^\rho(s,a)+g_h(s,a)].
\end{equation}
The current update changes no current action value or later value.
Stage-splicing closure keeps the resulting policy in $\mathcal R(b,e)$.
These identities justify the partial-replacement premise of \cref{lem:mean}.

\subsection{The observation law and conditional means}\label{app:law}
Let $\mathcal R_h(s,a)$ be the Borel reward probability measure on $[0,1]$.
For a finite state--action path $z=(s_1,a_1,\ldots,s_H,a_H,s_{H+1})$, its
probability under $b$ is
\[
p_b(z)=\mathbf1\{s_1\text{ is the prescribed initial state}\}
\prod_{h=1}^H b_h(a_h\mid s_h)P_h(s_{h+1}\mid s_h,a_h).
\]
The trajectory law is the finite mixture, with weights $p_b(z)$, of the
product reward measures $\bigotimes_{h=1}^H\mathcal R_h(s_h,a_h)$ attached
to those paths. It is a probability measure on the finite path space times
$[0,1]^H$. Its stage-$h$ pair marginal is $\mu_h$, and integrating the observed
return gives $J(b)$. The data law is its $N$-fold product. This construction
retains arbitrary Borel reward laws and the \mbox{stated conditional product convention.}

In this subsection and the next, write $g_t$ for the auxiliary corrections $g_t^*$.
For fixed bounded corrections and a policy $\rho$ satisfying
\cref{eq:corrected} on layers $t>h$, put
$U_h=\sum_{t=h}^H R_t+\sum_{t=h+1}^H g_t(S_t,A_t)$.
Then $U_H=R_H$ and $U_h=R_h+g_{h+1}(S_{h+1},A_{h+1})+U_{h+1}$.
For a logger-supported pair \mbox{$(s,a)$, backward conditioning gives}
\begin{align*}
&\bE_{b}[U_h\mid S_h=s,A_h=a]\\
&\quad=r_h(s,a)+\sum_{s'}P_h(s'\mid s,a)\sum_{a'}b_{h+1}(a'\mid s')
 [\repqty{g_{h+1}(s',a')}+q_{h+1}^\rho(s',a')]\\
&\quad=r_h(s,a)+\sum_{s'}P_h(s'\mid s,a)v_{h+1}^\rho(s')
=\repqty{q_h^\rho(s,a)}.
\end{align*}
The first equality uses induction, the second the correction identity, and
the third the original Bellman equation. At $h=H$ the continuation is zero.
Pairs of zero logger mass impose no conditional-expectation constraint. Layer
closure ensures that only valid-layer identities are used. Thus \cref{lem:mean}
holds under the full law of the observed rewards.

\subsection{Exponential concentration along the observed suffix}\label{app:mgf}
{\rightskip=0pt plus 1.5em\relax
\textbf{Centered increments.}\enspace
Fix any processed auxiliary history, hence its corrections and actual policy
$\rho$. With the \mbox{current pair fixed, define}
\begin{align}
\xi_h&=R_h+v_{h+1}^\rho(S_{h+1})-q_h^\rho(S_h,A_h),\nonumber\\
\xi_t&=R_t+g_t(S_t,A_t)+v_{t+1}^\rho(S_{t+1})-v_t^\rho(S_t),\quad t>h.
\label{eq:increments}
\end{align}
These increments satisfy
\[
Y_h-q_h^\rho(S_h,A_h)=\xi_h+\sum_{t=h+1}^H\xi_t.
\]
The equality is pathwise: the state potentials telescope and
$v_{H+1}^\rho=0$. The first increment has conditional mean zero given the
history through $(S_h,A_h)$, by the Bellman equation. For $t>h$, condition on
the history through $S_t$, before drawing $A_t$. Its conditional mean is
\[
\sum_a b_t(a\mid S_t)
 \left[r_t(S_t,a)+g_t(S_t,a)+P_tv_{t+1}^\rho(S_t,a)\right]-v_t^\rho(S_t)
=0,
\]
by \cref{eq:corrected}. The logger is fixed and memoryless, so this identity
also holds conditional on earlier observed rewards and states.
\textbf{Exponential bound.}\enspace
Since $R_t\in[0,1]$, $|g_t|\le H$, and $q_t^\rho,v_t^\rho\in[0,H]$,
every increment has magnitude at most $3H$. Conditional Hoeffding gives
\[
\bE[\exp(z\xi_t)\mid\text{preceding history}]
\le\exp(9H^2z^2/2).
\]
Repeated conditioning multiplies these bounds over the $H-h+1$ remaining
steps. The resulting conditional variance proxy is $9H^2(H-h+1)\le9H^3$.
Thus the auxiliary label satisfies
\begin{equation}\label{eq:mgf}
\bE_{b}[\exp\{z(Y_h^*-q_h^\rho)\}\mid S_h,A_h]
\le\exp(9H^3z^2/2),\qquad z\in\bR.
\end{equation}
The multiplier $z$ may be any fixed function of $(S_h,A_h)$ after that pair
has been observed. This version supplies the scalar tests in the regression
argument below. Independence is used between sampled trajectories; within
each trajectory the exponential bounds are conditional.\par}

The formal proof integrates the original Borel reward laws at each step and
then the finite Markov path weights. It proves the same scalar exponential
test with a pair-dependent multiplier. No replacement of the reward law by
its mean, additional trajectory observation, or independent-transition model
is used in this concentration step.

\subsection{Scalar and weighted ridge confidence}\label{app:ridge}
\textbf{Scalar confidence.}\enspace
Fix the already processed blocks and their auxiliary suffix. Write $X_j$ for
the stage-$h$ feature vector of trajectory $j$ in the fresh block, and
$\eta_j=Y_j^*-X_j^\top\theta$ for its centered label noise, where
$\norm{\theta}_2\le1$. The current state--action pairs take finitely many values.
Conditioning their independent trajectories on these pairs preserves a product
law: for a design fiber of positive mass, its joint conditional measure is the
product of the individual conditional trajectory measures. Zero-mass fibers
can be omitted. Equation~\eqref{eq:mgf} therefore gives independent,
conditionally $\sigma_H$-sub-Gaussian noises on each design fiber. Conditioning
only on feature vectors gives the same conclusion by grouping finite pair
fibers, or one may retain the pair design throughout.

Let $V=I+\sum_jX_jX_j^\top$ and $\widehat\theta=V^{-1}\sum_jX_jY_j^*$.
For a valid stage-$h$ pair $(s,a)$, put $x=\psi_h(s,a)$,
$q(x)=x^\top\theta=q_h^\rho(s,a)\in[0,H]$,
$t=\sqrt{x^\top V^{-1}x}$ and $w(x)=\min\{1,t\}$.
\mbox{The prediction decomposition is}
\[
x^\top(\widehat\theta-\theta)
 =\sum_jx^\top V^{-1}X_j\eta_j-x^\top V^{-1}\theta.
\]
Since $V\succeq I$, Cauchy--Schwarz gives
$|x^\top V^{-1}\theta|\le t\norm{\theta}_{V^{-1}}\le t$.
Moreover,
\[
\sum_j(x^\top V^{-1}X_j)^2
 =x^\top V^{-1}(V-I)V^{-1}x\le t^2.
\]
When $t>0$, the first term divided by $t$ has conditional moment-generating
function at most $\exp(\sigma_H^2z^2/2)$, for every real $z$.
Taking the sum of the two signed exponential bounds controls its absolute value.
For $0<t\le1$, clipping cannot increase the prediction error.
For $t>1$, the clipped error is at most $H$ because both values lie in $[0,H]$.
It follows, for every $z\ge0$, that
\begin{equation}\label{eq:scalar-mgf}
\bE\!\left[\exp\!\left(z\frac{|\widehat q(x)-q(x)|}{w(x)}\right)
 \middle|X\right]\le2\exp(Hz+\sigma_H^2z^2/2).
\end{equation}
If $t=0$, positive definiteness gives $x=0$, both predictions are zero, and
we define the ratio to be zero. Thus the same bound holds in that case.

\textbf{Weighted confidence.}\enspace
Let $\xi$ be any finite nonnegative measure on query pairs, fixed conditional
on the design independently of the current noise. Set $W=\sum_x\xi(x)w(x)$.
If $W=0$, the weighted error vanishes. Otherwise
$p_x=\xi(x)w(x)/W$ are probability weights. Jensen's inequality gives
\[
\exp\!\left(z\frac{\sum_x\xi(x)|\widehat q(x)-q(x)|}{W}\right)
 \le\sum_{x:w(x)>0}p_x
          \exp\!\left(z\frac{|\widehat q(x)-q(x)|}{w(x)}\right).
\]
Taking conditional expectations and using \cref{eq:scalar-mgf} gives the same
exponential bound for the weighted error. No independence of different query
predictions has been used. Markov's inequality, optimized at
$z=\sqrt{2\log(2/\alpha)}/\sigma_H$, implies
\begin{equation}\label{eq:ridge-bound}
\bP\!\left\{\sum_x\xi(x)|\widehat q(x)-q(x)|
 >[H+\sigma_H\sqrt{2\log(2/\alpha)}]W\,\middle|X\right\}\le\alpha.
\end{equation}
The bound also covers a random query measure
by conditioning on it when it is independent of the regression noise given
the design. It does not cover arbitrary measures selected after fitting.

For a fixed independent query $(s,a)$, take the sum of a point mass at $(s,a)$
and the target action law at $s$. The left side of the corresponding weighted
error bounds
$|\widehat q_h^{*,e}(s)-\widehat q_h^*(s,a)-\Delta_h(s,a)|$ by the triangle
inequality, and its weighted width is $\bar w_h^e(s)+w_h(s,a)$.
This yields a valid advantage interval with failure at most $\alpha$, without
a factor depending on the number of target actions.

\paragraph{Why clipping precedes averaging.}
Rescaling removes polynomial norm dependence from the ridge bias but permits
large leverage in unobserved directions. Actionwise caps retain the probability
weight of a rare target action. If an action has probability $p$ and leverage
norm $1/p$, with zero widths elsewhere, capping the average gives one, whereas
averaging the capped widths gives $p$. The latter quantity, together with
clipped action predictions, is what the \mbox{weighted confidence argument controls.}

\subsection{A split refinement of the radius}\label{app:splitradius}
The radius $\beta w$ multiplies one capped leverage by the sum of a range
term and a noise term. The two can be separated for each prediction. Fix a
leverage cap $\tau\in(0,1]$. For $x=\psi_h(s,a)$ and $t=\norm{x}_{V^{-1}}$, define
\begin{equation}\label{eq:splitradius}
r_\tau(x)=\begin{cases}
H,& t>\tau,\\[2pt]
\norm{V^{-1}x}_2+(\beta-H)\sqrt{t^2-\norm{V^{-1}x}_2^2},& t\le\tau,
\end{cases}
\end{equation}
and let
$c_h(s,a)=\sum_{a'}e_h(a'\mid s)\,r_\tau(\psi_h(s,a'))+r_\tau(\psi_h(s,a))$.
\begin{proposition}[Split radius]\label{prop:splitradius}
Let $H/\beta\le\tau\le1$. Under the assumptions of \cref{thm:main},
\cref{alg:ope} with $c_h$ in place of $\beta[\bar w_h^e+w_h]$ satisfies the
conclusions of \cref{thm:main} and \cref{cor:count} with the same sample
count. Moreover $r_\tau(x)\le\beta w(x)$ for every $x$ on every dataset.
\end{proposition}
\begin{proof}
\emph{Domination.} If $t>\tau$, then $w=\min\{1,t\}\ge\tau$ and
$r_\tau=H\le\beta\tau\le\beta w$. If $t\le\tau\le1$, $V\succeq I$ gives
$\norm{V^{-1}x}_2\le t$, so $r_\tau\le(1+\beta-H)t\le\beta w$ because $H\ge1$.

\emph{Validity.} Keep the notation of the scalar confidence argument. For
$t>\tau$ the clipped error is at most $H$. For $t\le\tau$, clipping does not
increase the error, and the prediction decomposition gives
$|\widehat q(x)-q(x)|\le\norm{V^{-1}x}_2+|N_x|$, where
$N_x=\sum_jx^\top V^{-1}X_j\eta_j$ and
$\sum_j(x^\top V^{-1}X_j)^2=t^2-\norm{V^{-1}x}_2^2=:\nu(x)^2$.
When $\nu(x)>0$, $N_x/\nu(x)$ has conditional moment-generating function at
most $\exp(\sigma_H^2z^2/2)$; otherwise $N_x=0$. For a query measure $\xi$ as
in the weighted confidence argument, put $W_\nu=\sum_{x:t\le\tau}\xi(x)\nu(x)$.
If $W_\nu=0$ the noise terms vanish. Otherwise, for $z\ge0$, Jensen's
inequality with weights $\xi(x)\nu(x)/W_\nu$ gives
$\bE[\exp(z\sum_{x:t\le\tau}\xi(x)|N_x|/W_\nu)\mid X]\le2\exp(\sigma_H^2z^2/2)$, and
Markov's inequality at $z=\sqrt{2\log(2/\alpha)}/\sigma_H$ yields
\[
\bP\Bigl\{\sum_x\xi(x)|\widehat q(x)-q(x)|>\sum_x\xi(x)r_\tau(x)\,\Big|\,X\Bigr\}\le\alpha .
\]

\emph{Use in the main proof.} The query-agreement event of \cref{app:events}
needs a valid advantage interval with failure at most $\alpha$ at each
independent query; the display supplies it for the sum of a point mass and
the target action law. The transfer step of \cref{app:transfer} uses the
population prediction bound, which is unchanged, and
$\bE_{d_h^eb_h}c_h\le\beta W_h$, which follows from domination. The
soft-thresholding, projection and leverage steps are unchanged.
\end{proof}
The first summand of $r_\tau$ is deterministic given the design. Below the cap
it bounds the ridge bias and decays as $1/n$ in a well-observed direction, while the noise
width decays as $n^{-1/2}$. Above the cap the radius is the whole range, which
gives a guarantee without any probability or realizability premise:
\begin{corollary}[Zero correction above the cap]\label{cor:zerocorrection}
Let $\tau>0$ and replace $\beta-H$ in \cref{eq:splitradius} by any
nonnegative multiplier. If the logged action at a query has leverage above
$\tau$, or every action in the target's support does, then $g_h=0$ at that
query on every dataset.
\end{corollary}
\begin{proof}
In either case $c_h\ge H$, while clipped predictions give a proposed
correction of magnitude at most $H$; soft-thresholding returns zero.
\end{proof}
Since $t^2$ is about the reciprocal of the effective number of observations
in the direction of $x$, the cap $\tau$ withholds corrections that rest on
fewer than about $\tau^{-2}$ observations. \Cref{app:numerical} examines
rules that keep the deterministic summand and reduce the noise multiplier.

\subsection{Integrated leverage without covariance invertibility}\label{app:leverage}
For iid $X_1,\ldots,X_n$ with $\norm{X_i}_2\le B$, let
$V_i=I+\sum_{j=1}^iX_jX_j^\top$ and
$\mathcal L_n=\bE_X\min\{1,X^\top V_n^{-1}X\}$, using an independent vector $X$
of the same distribution. With probability at least $1-\alpha$,
\begin{equation}\label{eq:leverage-full}
\mathcal L_n\le\frac4n[d\log(1+nB^2/d)+\log(1/\alpha)].
\end{equation}
\begin{proof}
Put $u_i=X_i^\top V_{i-1}^{-1}X_i$, $f_i=\min\{1,u_i\}\in[0,1]$, and
$m_i=\bE[f_i\mid X_1,\ldots,X_{i-1}]$.
For $z\in[0,1]$, $e^{-z}\le1-z/2$, hence
\[
\bE[e^{m_i/2-f_i}\mid X_1,\ldots,X_{i-1}]
\le e^{m_i/2}(1-m_i/2)\le1.
\]
Iteration gives $\bE\exp(\sum_i(m_i/2-f_i))\le1$.
Since $V_n\succeq V_{i-1}$, inverse monotonicity gives
$m_i\ge\mathcal L_n$ for every realized sample.
The determinant lemma and $\min\{1,z\}\le2\log(1+z)$ for $z\ge0$ give
\[
\sum_i f_i\le2\sum_i\log(1+u_i)=2\log\det V_n.
\]
Thus $\bE\exp(n\mathcal L_n/2-2\log\det V_n)\le1$.
Markov's inequality and the determinant bound imply
\[
\mathcal L_n\le[4\log\det V_n+2\log(1/\alpha)]/n
\le4[d\log(1+nB^2/d)+\log(1/\alpha)]/n.
\]
\end{proof}
We retain the looser factor four on the confidence logarithm to simplify tuning.
The leverage cap is active in general and is retained throughout the
proof. No population covariance inverse is used. This is a standard elliptical-potential argument; the
trajectory version also appears as Lemma~26 of \citet{tkachuk2026trajectory}.

\section{Auxiliary recursion, coupling and the error bound}\label{app:induction}
\subsection{Measurable recursion and finite-query agreement}\label{app:events}
Initialize the auxiliary policy with the logger and its correction list empty.
At stage $h$, use the already defined $g_t^*$, $t>h$, in the labels and compute
the same ridge fit, predictions and proposed correction as the public rule.
Project that proposal by \cref{eq:projection}. For a nonzero exact advantage,
set $\lambda_h=g_h^*/\Delta_h$, and set it to zero otherwise. Projection ensures
$0\le\lambda_h\le1$ and $g_h^*=\lambda_h\Delta_h$, including at a zero advantage.
Splice \cref{eq:policy} into the auxiliary policy at stage $h$.

\proofstep{Unconditional structural invariant}
The initial logger is in $\mathcal R(b,e)$. Stage-splicing closure implies
membership of every auxiliary policy on every history. The corrected-value
identity holds at the updated stage because $g_h^*=\lambda_h\Delta_h$.
Its action values depend only on future kernels, which are unchanged; earlier
updates cannot affect this or any later identity. Induction therefore proves
all processed suffix identities without a confidence hypothesis.
The policy $\rho^{>h}$ and corrections used by the stage-$h$ fit are
$\mathcal F_{>h}$-measurable. Conditional on these later blocks, the fresh
block $D_h$ retains its original trajectory law. The invariant therefore
gives its label mean by \cref{lem:mean}; fixing its pair design then gives
the independent centered noises of \cref{app:ridge}. Realizability and the
bounded-reward suffix argument justify \cref{eq:ridge-bound} on each such fiber.

\proofstep{Measurability}
The auxiliary recursion uses finite Bellman sums, positive-definite matrix
inversion, clipping, and division on a nonzero denominator with a specified
zero fallback. All are Borel operations. The exact advantages and policy
kernels are therefore measurable functions of the processed blocks. The
public rule is measurable by the same operations without projection.
All events below are finite sums or intersections of inequalities involving
these functions. Realizing parameters are chosen only to prove each fixed
fiber's bound; no parameter selection is used to define \mbox{an event or recursion.}

\proofstep{Independent queries}
For $k<h$ and $j\in[n]$, let $Z_{khj}=(S_h^j,A_h^j)$ in block $D_k$.
This pair is independent of $D_h$ and of the processed blocks $D_{h+1},\ldots,D_H$.
Fixing those blocks, the current pair design, and $Z_{khj}$ leaves the
regression noise with the product conditional law used in \cref{app:ridge}.
The query version of \cref{eq:ridge-bound} bounds the auxiliary advantage
interval's failure by $\alpha$. Integrating over the design, query and suffix
history proves the same unconditional bound. Layer validity holds almost
surely under the trajectory law, so every realization is used only on its
specified domain. No later observation from a trajectory of $D_h$ is being
conditioned upon as an independent query.

Let $\mathcal A$ be the intersection of the valid-interval events for all
these queries. A union bound gives
\begin{equation}\label{eq:adaptive-union}
\bP(\mathcal A^{\mathsf c})\le nH(H-1)\alpha/2\le\delta/4.
\end{equation}
On $\mathcal A$, \cref{lem:scalar} gives
$\widetilde g_h(Z_{khj})=g_h^*(Z_{khj})$ for every query. Backward induction
now equates the public and auxiliary fits. At $H$ both labels are the observed
rewards. If later fits agree, the proposed corrections agree as functions;
the queried equality with $g_t^*$ then equates each stage-$h$ label and fit.
Thus both root outputs agree. Corrections at pairs absent from all earlier
blocks may differ, and no pointwise confidence claim is made there.

\subsection{Target-only transfer and the root fit}\label{app:transfer}
Let $\xi_1=\nu_1^e$ and
$\xi_h(s,a)=d_h^e(s)[e_h(a\mid s)+b_h(a\mid s)]$ for $h\ge2$.
These measures are fixed by the population model, independently of the
current block noise and all data. Conditional on any later-block history,
\cref{eq:ridge-bound} therefore controls their auxiliary prediction error.
Integrating these conditional bounds and taking a union over stages yields
an event $\mathcal P$ with $\bP(\mathcal P^{\mathsf c})\le H\alpha\le\delta/4$.
Define $W_h=\sum\xi_hw_h$ and let $\mathcal L$ be simultaneous leverage
success from \cref{eq:leverage-full}, with per-stage budget $\delta/(2H)$.
Then $\bP(\mathcal L^{\mathsf c})\le\delta/2$.
On this event, simultaneously over stages,
\begin{equation}\label{eq:leverage}
\mathcal L_h:=\bE_{\mu_h}w_h^2\le
u_n:=\frac4n[d\log(1+nB^2/d)+\ell].
\end{equation}
These events need not be independent.

On $\mathcal P$, the triangle inequality and the definition of $\xi_h$ give
\[
\bE_{d_h^eb_h}|\Delta_h-m_h^*|
\le\sum_{s,a}d_h^e(s)[e_h(a\mid s)+b_h(a\mid s)]
              |q_h^\rho(s,a)-\widehat q_h^*(s,a)|\le\beta W_h.
\]
Also $\bE_{d_h^e b_h}c_h=\beta W_h$. Actionwise clipping gives
$|m_h^*|\le H$. Soft-thresholding does not increase this magnitude, so its
outer $[-H,H]$ clipping is inactive and
$|m_h^*-\widetilde g_h|\le c_h$. Since projection cannot increase
distance to $\Delta_h$,
\[
\bE_{\tarqty{d_h^e}b_h}|\repqty{\Delta_h-g_h^*}|\le2\errqty{\beta W_h}.
\]
{\rightskip=0pt plus 1.5em\relax
For either distribution $\eta$ in \cref{eq:two-distributions},
$\bE_\eta w_h\le\sqrt{\bE_\eta w_h^2}\le\sqrt{C_e\mathcal L_h}$.
\mbox{Expanding $W_h$ therefore gives}
\begin{equation}\label{eq:contrast-transfer}
W_1\le\sqrt{C_e\mathcal L_1},\qquad
W_h\le2\sqrt{C_e\mathcal L_h}\quad(h\ge2).
\end{equation}
If a logger state has zero mass, target coverage forces its target mass to
zero; no \mbox{occupancy}~\mbox{division}~is~\mbox{required.}\par}

Set $\rho_1=e_1$. For
$\bar\Delta_h(s)=\sum_a e_h(a\mid s)q_h^\rho(s,a)-v_h^\rho(s)$, Bellman recursion gives
\[
v_h^e(s)-v_h^\rho(s)=\bar\Delta_h(s)+
\sum_{a,s'}e_h(a\mid s)P_h(s'\mid s,a)
 [v_{h+1}^e(s')-v_{h+1}^\rho(s')].
\]
{\rightskip=0pt plus 1.5em\relax
Multiplying by $d_h^e(s)$ and summing telescopes the future terms.
The terminal values and $\bar\Delta_1$ vanish, proving \cref{eq:performance}.
On $\mathcal P\cap\mathcal L$, this bounds the continuation error by
$4\beta\sum_{h=2}^H\sqrt{C_e\mathcal L_h}$ and the auxiliary root error by
$\beta\sqrt{C_e\mathcal L_1}$. On $\mathcal A$ its output is the public one.
The combined failure probability is at most
$Q\alpha+H\alpha+\delta/2\le\delta$, yielding \cref{eq:error}.
At $H=1$ the coupling and continuation sums are empty, so the argument reduces
to root regression. No occupancy of a \mbox{replacement policy requires coverage.}\par}

\section{Explicit count and public estimator}\label{app:count}
\subsection{Solving the logarithmic sample threshold}\label{app:inversion}
For $0<\eps\le H$, define the public quantities
\begin{align}
D&=d+\ell+d\log(1+B^2),& E&=1+\log(8H^2/\delta),\nonumber\\
K&=128C_eH^4/\eps^2,& L&=2304C_eH^5/\eps^2,\nonumber\\
M_0&=1+KD+LDE,& n_\star&=\left\lceil64M_0\log^2(64M_0)\right\rceil,
\qquad N_\star=Hn_\star.\label{eq:count}
\end{align}
We verify the accuracy guarantee at $n=n_\star$.
Put $T=d\log(1+n)+\ell+d\log(1+B^2)$ and $u=\log(8nH^2/\delta)$.
Since $d\ge1$, $d\log(1+nB^2/d)+\ell\le T$. The scalar radius obeys
\[
\beta^2\le2H^2+36H^3u,\qquad C_eu_n\le4C_eT/n.
\]
Using $4H-3\le4H$, the square of the right side of \cref{eq:error} is at most
\begin{equation}\label{eq:threshold}
\frac{128C_eH^4T+2304C_eH^5uT}{n}
 =\eps^2\frac{KT+LuT}{n}.
\end{equation}
Let $z=\log(64M_0)>4$. Since $M_0\ge1$, rounding gives
$64M_0z^2\le n\le65M_0z^2$, and $z\le64M_0$ gives
\[
8n\le520M_0z^2\le520M_0(64M_0)^2\le(64M_0)^4.
\]
Hence $\log(8n)\le4z$. For $n\ge1$,
$T\le D\log(8n)$ and $u\le E\log(8n)$. Therefore
\[
KT+LuT\le4KDz+16LDEz^2
 \le16(KD+LDE)z^2\le16M_0z^2\le n.
\]
Equation~\eqref{eq:threshold} proves the guarantee. Also
$N_\star\le65HM_0\log^2(64M_0)$, which gives \cref{eq:rate}:
$D$ is linear in $d$ up to logarithms, while $E$ carries no polynomial
dimension factor. The additive $H$ term is absorbed for $0<\eps\le H$ and
$C_e,B,d\ge1$. The prescription uses only public inputs, with no sample count
inside its defining logarithms and no state or action cardinality.

\subsection{Numerical scale of the sufficient count}\label{app:calibration}
At $H=d=3$, $B=1$, $C_e=4$ and $\delta=0.05$, \cref{eq:count} gives
$N_\star\approx1.89\times10^{13}$ for $\eps=1$ and
$2.72\times10^{15}$ for $\eps=0.1$. These conservative constants certify a
sufficient threshold; they are not practical sample recommendations.
Directly checking \cref{eq:error} gives sufficient total counts
$3\,595\,926\,927$ and $519\,319\,701\,162$, respectively, about
$5200$ times smaller. The public-parameter procedure below verifies these
inequalities using rational upper bounds; even these counts are large.
Numerical diagnostics run below this threshold and check the
mechanism and implementation on finite examples. They do not verify the
high-probability guarantee at those smaller counts. For $\eps\ge H$, a
constant output already meets the error tolerance without data.

\subsection{A deterministic alternative to the closed count}\label{app:directcount}
Theorem~\ref{thm:main} holds at every fixed positive integer block size.
Thus a count chosen from public parameters alone is sufficient whenever its
right side is at most $\eps$. This is not a data-dependent stopping rule.
The Lean theorem \texttt{estimateLinearAtCount\_guarantee} establishes this
contract under the actual observation law; the closed count is a corollary.

For rational public inputs, a rational-arithmetic procedure checks an
upper bound on the square of the right side. Write $x=2^k y$, $1\le y<2$,
$t=(y-1)/(y+1)$. The identity \mbox{and positive remainder bound}
\[
\log y=2\sum_{j=0}^{K-1}\frac{t^{2j+1}}{2j+1}+R_K,\qquad
0\le R_K\le\frac{2t^{2K+1}}{(2K+1)(1-t^2)}
\]
follow by integrating the geometric series. Apply the same bound to $\log2$,
combine with $k\log2$, and round outward to dyadic rationals. Integer square
root with upward rounding bounds $\sqrt{18H^3\log(8nH^2/\delta)}$ in $\beta$.
All remaining operations use exact fractions. The program starts from an
upward-rounded closed prescription and retains a checked sufficient upper
endpoint while bisecting; it reports failure if the initial enclosure is too
coarse. It claims sufficiency, not the smallest integer. Neither the enclosure
program nor floating-point regression is a Lean-verified executable.

\subsection{Totality, quantifiers, and sample extraction}\label{app:public}
Fix the finite public spaces, horizon, initial state, target, features, bounds,
accuracy, confidence, and available count $N$. Normalize by \cref{eq:normalize}
and compute $n_\star$ from \cref{eq:count}. If $N<Hn_\star$, define the
estimate to be zero. Otherwise take a fixed prefix of length $Hn_\star$,
reshape it into $H$ blocks, and apply \cref{alg:ope}. This defines the rule
also on off-law paths. Reward coordinates lie in $[0,1]$ by the observation type.

Prefix projection sends the $N$-fold trajectory product to its
$Hn_\star$-fold product; finite reindexing and currying then give $H$
independent blocks of $n_\star$ trajectories, establishing the required sampling
law for every $N\ge N_\star$. Finite feature evaluations, positive-definite matrix
inversion, quadratic forms, square roots, and clipping are measurable.
Their backward composition makes \mbox{the public rule measurable.}

The rescaled realizing parameter is $(F/B)\theta_h^\pi$, of norm at most
$FL_\theta/B\le1$; $F,B\ge1$ avoid division by zero. This works even if an
original norm bound is zero. The rule uses no unknown model information, so
quantifying over compatible MDPs, reward laws, and loggers after constructing
it proves the uniform endpoint. Lean allows all $\eps>0$ and $0<\delta\le1$;
the paper states \mbox{the customary nontrivial range.}

\subsection{Evaluating the correction functions}\label{app:computation}
Store $(V_h^{-1},\widehat\theta_h)$ at each stage. Evaluating $g_h(s,a)$
requires the clipped predictions and quadratic forms for every target action,
followed by two finite action averages. This takes $O(|\cA|d^2)$ arithmetic
operations with direct evaluation. There are at most
$nH(H-1)/2$ such evaluations in all labels. Including ridge fitting, the total
real-arithmetic operation count is
\[
O\!\left(Hd^3+N_\star d^2+N_\star H|\cA|d^2\right).
\]
This excludes feature/target query costs and public logarithmic tuning.
No state-space enumeration or policy search is involved.
By comparison, no efficient implementation is known for the evaluation
baseline of \citet[Section~4.4, footnote~17]{tkachuk2026trajectory}.
Our count is a paper-level calculation, not a Lean-verified bit-complexity
result. The effect of finite precision near shrink~\mbox{thresholds}~\mbox{remains}~\mbox{unproved.}

\section{Core separations and legal examples}\label{app:families}
\Needspace{7\baselineskip}
\subsection{A strict separation with growing dimension}\label{app:restrictedseparation}
We prove \cref{prop:restrictedseparation}.
\begin{proof}
Use actions $\{0,1,\ldots,m\}$, one root, second-stage states
$x_1,\ldots,x_m$, and a terminal state. Root action $i\ge1$ leads to $x_i$;
action zero leads to $x_1$. The root reward means are
$c_0=c_1=0$ and $c_i=1/4$ for $i\ge2$. At every $x_j$, action zero has
reward one and every positive action has reward mean $u$. Rewards are
independent Bernoulli draws with these means, conditional on the visited
pairs; transitions are deterministic and the terminal state is observed.
At every state the target chooses action one and the logger uses
\[
b(0)=0,\qquad b(1)=\tfrac12,\qquad
b(i)=\frac{1}{2(m-1)}\quad(2\le i\le m).
\]
Choose the public features
\[
\phi_1(\mathrm{root},i)=(1/2,2c_i),\qquad
\phi_2(x_j,i)=
\begin{cases}(0,1),&i=0,\\(1,0),&i\ge1.\end{cases}
\]
Their norms are at most one. Every policy supported on the positive actions
has second-stage value $u$ at every $x_j$. Its action values, including the
current action zero, are represented by
$\theta_1=(2u,1/2)$ and $\theta_2=(u,1)$.
Both squared norms are at most $5/4<4$. This proves the support condition
uniformly over all such stochastic policies.

The target visits $(\mathrm{root},1)$ and $(x_1,1)$ with probability one.
Their logger occupancies are $1/2$ and $1/4$. All other target occupancies
vanish, so $C_e=4$ exactly. The target return is $u$; \mbox{the logger return is $u+1/8$.}

Let $\pi^0$ choose action one everywhere. For $1\le i\le m$, let $\pi^i$
choose action zero only at $x_i$. On root actions $j=1,\ldots,m$,
\begin{equation}\label{eq:rootrank}
q_1^{\pi^i}(\mathrm{root},j)
-q_1^{\pi^0}(\mathrm{root},j)
=(1-u)\mathbf1\{j=i\}.
\end{equation}
These $m$ vectors span $\mathbb R^m$. If an all-policy feature matrix on the
root pairs had $d'$ columns, every difference would lie in its column space,
forcing $d'\ge m$. This rank argument imposes no parameter norm constraint.
For the supplied features, root actions two and three have identical
features but, under $\pi^2$, values $5/4$ and $u+1/4$.
Both root pairs have positive logger probability. Thus their distinct values
cannot be represented by any common parameter, regardless of its norm.
\end{proof}

\subsection{F3: infinite mixture coverage and failed Bellman completeness}\label{app:f3}
Fix $m\ge2$, $p\in[0,1/2]$, and $u\in[1/4,1/2]$. The decision layers
are $\{s_1\}$, $\{l,r\}$, and $\{x,y_1,\ldots,y_m,z\}$, followed by a
terminal state. Actions are $0,1$. Let $\mathbf{e}_1,\mathbf{e}_2,\mathbf{e}_3$ denote standard basis
vectors; these feature symbols are distinct from the target policy $e$.
Table~\ref{tab:f3} specifies the features, transitions, and rewards.
Every unlisted final transition goes to the terminal state. All rewards are
deterministic except the Bernoulli reward at $z$.

The target takes action $1$ at $s_1,l$ and action $0$ elsewhere. The logger
is uniform except that $b(1\mid l)=p$. This model has $m+5$ nonterminal
states. It is legal under the conditional product convention: the sole random
reward is paired with a deterministic terminal transition.

\begin{table}[htbp]
\centering\tablecaptionlayout
\caption{\textbf{The F3 model.} Features and target are independent of $u$.}
\label{tab:f3}
\begingroup\tablelayout
\begin{tabularx}{\linewidth}{@{}llcYl@{}}
\toprule
\textbf{State} & \textbf{Action} & \textbf{Feature} & \textbf{Next state} & \textbf{Reward} \\
\midrule
$s_1$ & $0,1$ & $\mathbf{e}_1,\mathbf{e}_2$ & $l,r$, respectively & $0$ \\
$l$ & $0$ & $\mathbf{e}_1$ & $x$ & $0$ \\
$l$ & $1$ & $\mathbf{e}_1$ & Uniform on $y_1,\ldots,y_m$ & $0$ \\
$r$ & $0,1$ & $\mathbf{e}_2,\mathbf{e}_3$ & $z$ & $0,1/4$, respectively \\
$x$ & either & $\mathbf{e}_1$ & Terminal & $1/4$ \\
$y_i$ & either & $\mathbf{e}_2$ & Terminal & $1/4$ \\
$z$ & either & $\mathbf{e}_3$ & Terminal & Bernoulli$(u)$ \\
\bottomrule
\end{tabularx}\endgroup
\end{table}

\proofstep{All-policy realizability and norms}
For every stochastic memoryless policy $\pi$, use the parameters
\begin{equation}\label{eq:f3-witnesses}
\begin{aligned}
\theta_3^\pi&=(1/4,1/4,u),&
\theta_2^\pi&=(1/4,u,u+1/4),\\
\theta_1^\pi&=(1/4,u+\pi(1\mid r)/4,0).
\end{aligned}
\end{equation}
Substitution into the Bellman equations verifies every state--action value.
Their squared norms are at most $3/8$, $7/8$, and $5/8$, respectively.
Every feature has norm one, so \cref{ass:real} holds with both original
bounds one. These witnesses cover arbitrary stochastic policies, including
policies with different action probabilities at each $y_i$.

\proofstep{Target return and coverage}
The target takes the right branch and receives no reward at $r$, so $J(e)=u$.
Its occupied pairs have target/logger ratios $2$ at $(s_1,1)$, $4$ at
$(r,0)$, and $4$ at $(z,0)$; all other target masses are zero. Thus $C_e=4$.
The unknown parameter $u$ changes the observed reward law and the target
return but not the public features or policy.

\proofstep{Mixture coverage}
A statewise mixture has root probability of $l$ in $[0,1/2]$, action-$1$
probability at $l$ in $[p,1]$, and action-$0$ probability at each last-layer
state in $[1/2,1]$. At $(y_i,0)$ its occupancy is therefore at most $1/(2m)$,
while the logger mass is $p/(4m)$. The ratio $2/p$ is attained by using the
logger at the root and the target at $l,y_i$. At $p=0$ the same pair witnesses
infinite coverage. At $(l,1)$ the ratio is at most $1/p$; at $(l,0)$ it is
at most one. At $x$ the mixture state mass is at most the logger state mass,
so its pair ratios are at most two. Right-branch ratios are at most four,
and root ratios at most two. Because $p\le1/2$, all are bounded by $2/p$.
The maximum ratio is therefore exactly the coefficient in \cref{prop:f3}.

\proofstep{Failure of target Bellman completeness}
Here the bounded linear class is
$\mathcal F_h=\{(s,a)\mapsto\phi_h(s,a)^\top\theta:\|\theta\|_2\le1,
\ 0\le\phi_h(s,a)^\top\theta\le H\}$ on the valid layer.
For a fixed policy $\pi$, closure would require
$\mathcal T_h^\pi f(s,a)=r_h(s,a)+\sum_{s'}P_h(s'\mid s,a)
\sum_{a'}\pi_{h+1}(a'\mid s')f(s',a')$
to belong to the current linear span for every $f\in\mathcal F_{h+1}$.
Choose the linear final value $f(s,a)=\phi_3(s,a)^\top \mathbf{e}_2$. It is bounded
in $[0,1]$, equals zero at $x$ and one at every $y_i$, and is action-independent.
Its one-step backups at $(l,0)$ and $(l,1)$ are zero and one. Both current
features equal $\mathbf{e}_1$, so no single linear parameter can represent that backup.
This is an explicit closure failure, even though all actual policy values are
realizable. Applying \cref{cor:count} with $(H,d,B,C_e)=(3,3,1,4)$ proves
the final claim of \cref{prop:f3}, uniformly over $m,p,u$.

\subsection{F2: an obstruction to covered skipping constructions}\label{app:obstruction}
The following condition describes a covered skipping construction.
We show that target coverage need not imply this additional premise.
A skipping construction chooses a statewise continuation probability
$\omega_G(s)$. Its skippy policy is $\omega_Gb+(1-\omega_G)e$.
For threshold $\alpha>0$, the usual range-based rule has $\omega_G(s)=0$
whenever $\operatorname{range}_G(s)\ge\alpha/\sqrt{2d}$.
A good construction satisfies
\[
\sup_\pi\max_{a,a'}[q_h^\pi(s,a)-q_h^\pi(s,a')]
\le\sqrt{2d}\,\operatorname{range}_G(s).
\]
Its rollout coverage bounds the occupancies of every policy following the
logger through a stage and the skippy policy afterward. Other requirements
of a good construction, including stopped-backup completeness, can only
restrict this class further; the obstruction below uses range domination alone.

In F2, $H=3$, $d=2$, and the layers are $\{s_1\}$, $\{l,r\}$, and
$\{x,y_1,\ldots,y_m\}$ for $m\ge2$. Root actions lead to $l,r$ with zero
reward and features $\mathbf{e}_1,\mathbf{e}_2$. At $l$, action $0$ leads to $x$ with reward
$1/2$ and feature $\mathbf{e}_1$; action $1$ leads uniformly to the $y_i$ with reward
zero and feature $\mathbf{e}_2$. At $r$, both actions lead to $x$ with reward $1/2$
and feature $\mathbf{e}_1$. At the last layer, action rewards are $1,1/3$ and
features $\mathbf{e}_1,\mathbf{e}_2$. All rewards are deterministic. The target takes action
$1$ at $s_1,l$ and action $0$ elsewhere. The logger is uniform except that
it always takes action $0$ at $l$.

For any policy $\pi$, let $v_x=v_3^\pi(x)$ and
$\bar v_y=m^{-1}\sum_i v_3^\pi(y_i)$. Valid realizing parameters are
\[
\theta_3^\pi=(1,1/3),\qquad
\theta_2^\pi=(1/2+v_x,\bar v_y),\qquad
\theta_1^\pi=(v_2^\pi(l),v_2^\pi(r)).
\]
Since $v_3^\pi\in[1/3,1]$ and $v_2^\pi\in[1/3,3/2]$, each parameter
has norm at most three; all features have norm one. The target return is
$3/2$, and its maximum occupancy ratio is four, attained at $(r,0)$.
The logger never visits any $y_i$ or the pair $(l,1)$.

Under the target, $q_2^e(l,0)=3/2$ and $q_2^e(l,1)=1$.
Range domination therefore forces every good construction to have
$\operatorname{range}_G(l)\ge1/(2\sqrt{2d})$.
For $0<\alpha\le1/2$, its skip rule satisfies $\omega_G(l)=0$.
A logger prefix of length one followed by the skippy policy consequently
puts mass $1/2$ on $(l,1)$ at stage two, while that pair has logger mass zero.
No finite rollout coverage bound exists \mbox{for any such construction.}

This is also a feature-direction obstruction to that proof route. Every
logger-supported stage-two feature equals $\mathbf{e}_1$, so any ridge design from
$n$ observations is $\operatorname{diag}(1+n,1)$. The pair $(l,1)$ has
feature $\mathbf{e}_2$ and squared leverage one, giving expected squared leverage at
least $1/2$ under that rollout for every sample size. Safe advantage OPE
does not need this quantity to vanish: the target never visits $l$, so its
state-weighted residual there contributes zero. Our target-coverage theorem
applies to F2 without the impossible covered-construction promise.
This example is an exact linear MDP and establishes no statistical hardness.

\subsection{Population failure of minimum-norm FQE}\label{app:fqe}
Fix $u\in[1/4,1/2]$. The two root actions lead deterministically to $l,r$,
respectively, with zero root reward and the same feature $(1,0)$.
Both actions at $l,r$ have deterministic reward $u$ and then terminate.
At $(l,1)$ the feature is $(0,1)$; at the other second-stage pairs it is $(1,0)$.
The target chooses action one at the root and at $l$, and zero at $r$.
The logger chooses both root actions equally, always chooses zero at $l$,
and is uniform at $r$. All policies have root action values $u$ and terminal
action values $u$, realized by $(u,0)$ and $(u,u)$; both norm budgets are one.
Target coverage is four, attained at $(r,0)$, and $J(e)=u$.

Define population FQE to minimize the logger-weighted squared Bellman error
backward, selecting the minimum Euclidean norm among minimizers at each stage.
The terminal loss is $(\theta_{2,1}-u)^2$, so the selected vector is $(u,0)$.
Its fitted target continuation is zero at $l$ and $u$ at $r$. Consequently
\mbox{the root loss is}
\[
\tfrac12\theta_{1,1}^2+\tfrac12(\theta_{1,1}-u)^2
=(\theta_{1,1}-u/2)^2+u^2/4.
\]
Its selected vector is $(u/2,0)$ and its target estimate is $u/2$.
These losses, minimum-norm minimizers and legal-model claims are formalized
in \texttt{MinimumNormFQE}. The corresponding isotropic ridge limit, with
penalty tending to zero in the population loss, has the same coefficients.
This does not cover other tie-breaking rules or a nonvanishing penalty.
The example is not statistical hardness: even averaging logged returns works
here. Its role is to exhibit a concrete failure \mbox{of ordinary fitted backups.}

\paragraph{A three-stage variant with a nonzero correction.}\label{app:fqethreestage}
Retain the root, second-stage features, rewards and policies above, but send
every second-stage action to a common state $w$. At stage three, actions
zero and one pay zero and one, with features $(0,0)$ and $(1,0)$, respectively,
then terminate. The logger is uniform at $w$ and the target chooses one.
All rewards are deterministic. For any stochastic Markov policy $\pi$, put
$p=\pi_3(1\mid w)$. Its global action values are realized by
\[
\theta_1^\pi=(u+p,0),\qquad
\theta_2^\pi=(u+p,u+p),\qquad \theta_3^\pi=(1,0).
\]
Thus $H=3$, $d=2$, $L_\phi=1$ and $L_\theta=3$ suffice uniformly in $u,p$;
features and target do not depend on $u$. The occupancy ratios remain at
most four, attained at $(r,0)$; the new target pair has ratio two.
The resulting returns and population minimum-norm FQE estimate are
\[
J(e)=u+1,\qquad J(b)=u+\tfrac12,\qquad
\widehat J_{\rm FQE,pop}=\tfrac{u+1}{2}.
\]
Indeed, terminal regression gives $(1,0)$, and the second-stage fit gives
$(u+1,0)$ because all logged second-stage features are $(1,0)$.
The fitted target values at $l,r$ are therefore zero and $u+1$; the root
fit averages them. Both FQE and return averaging have nonvanishing bias.
Here $\Delta_3(w,0)=1$: adding its full correction to logged zero actions
makes the terminal contribution one on every path. The preceding regression
then has the target-continuation mean $u+1$. Omitting all corrections instead
leaves the root fit at $u+1/2$ in the population limit. This paper calculation
illustrates the role of suffix correction; it is outside the Lean certificate
and concerns the specified FQE rule, not all estimators.

\section{Realizability conditions and boundary proofs}\label{app:restricted}
\subsection{Replacement and support policy classes}\label{app:restrictedtheorem}
The main assumption is already restricted to $\mathcal R(b,e)$, as defined
in \cref{eq:replacementclass}. We record the structural properties used by
the proof. Every kernel is nonnegative, and summing over $a'$ yields
$\sum_a b_h(a\mid s)[1-\lambda_h(s,a)+\lambda_h(s,a)]=1$.
The zero and unit arrays give $b$ and $e$, respectively. Choosing separate
arrays at separate stages shows closure under stagewise splicing.
Outside $U_h(s)=\operatorname{supp}b_h(\cdot\mid s)\cup
\operatorname{supp}e_h(\cdot\mid s)$, both terms vanish. Thus
support-restricted realizability implies \cref{ass:real}, proving
\cref{cor:supportreal}; no support or replacement-class oracle is introduced.

The auxiliary policy constructed in \cref{app:events} belongs to this class
on every history. This membership, together with \cref{ass:real}, supplies the
single realizing witness used on each conditional regression fiber. No
realizability outside the class is used elsewhere: conditional means come from
the original MDP, concentration from bounded rewards, and error transfer from
target coverage. Normalization rescales each such witness by $F/B$.
This explains why the same public estimator specializes directly to support
and all-policy realizability.

\subsection{A structural abstraction criterion}\label{app:structure}
We state and prove the abstraction criterion described in \cref{sec:examples}. All
conditions concern the population MDP and the supplied feature map; no
additional input is supplied to the learner. Let
$\zeta_h:\cS_h\to\mathcal Z_h$ be surjective maps, including at the terminal
layer, with
$\phi_h(s,a)=\bar\phi_h(\zeta_h(s),a)$ and
$\norm{\phi_h(s,a)}_2\le L_\phi$.
For every valid current pair, including actions outside $U_h(s)$, assume
\begin{align}
r_h(s,a)&=\bar\phi_h(\zeta_h(s),a)^\top\eta_h,
\label{eq:abstractreward}\\
\sum_{s':\zeta_{h+1}(s')=z'}P_h(s'\mid s,a)
&=\bar\phi_h(\zeta_h(s),a)^\top m_h(z')
\quad(z'\in\mathcal Z_{h+1}).\label{eq:abstracttransition}
\end{align}
The vector factors may be signed; the displayed transition probabilities
are those of the given legal MDP. For fixed $R,M\ge0$, require
\begin{equation}\label{eq:abstractnorms}
\norm{\eta_h}_2\le R,\qquad
\left\|\sum_{z'}m_h(z')f(z')\right\|_2
\le M\norm{f}_\infty
\quad\text{for every }f:\mathcal Z_{h+1}\to\bR.
\end{equation}
For a block $z$, set $U_h(z)=\bigcup_{s:\zeta_h(s)=z}U_h(s)$.
If $|\zeta_h^{-1}(z)|>1$, assume that at this block all actions in $U_h(z)$
have identical reward means and identical distributions of the next block.
Equations~\eqref{eq:abstractreward}--\eqref{eq:abstracttransition} already
make these quantities independent of the representative state within a block.
The extra assumption requires independence of the supported action as well.
No such extra assumption is imposed at singleton blocks.

\begin{proposition}[A sufficient abstraction condition]\label{prop:structure}
Under \eqref{eq:abstractreward}--\eqref{eq:abstractnorms} and the
supported-action equivalence condition above, every stochastic memoryless
policy supported on $U_h(s)$ has linear action values, globally in the given
features, with parameter norm at most $R+(H-h)M$ at stage $h$.
In particular, \cref{ass:real} holds with $L_\theta=R+(H-1)M$.
\end{proposition}

\begin{proof}
Fix any stochastic memoryless policy $\rho$ with
$\operatorname{supp}\rho_h(\cdot\mid s)\subseteq U_h(s)$ at every pair
$(h,s)$. We prove backward that $v_h^\rho$ is constant on each block and
$q_h^\rho$ has a global linear representation. At layer $H+1$ the value is
zero, hence blockwise constant. Suppose
$v_{h+1}^\rho(s')=\bar v_{h+1}^\rho(\zeta_{h+1}(s'))$.
The Bellman identity and the two factorizations give, for every $(s,a)$,
\begin{equation}\label{eq:abstractwitness}
q_h^\rho(s,a)=\phi_h(s,a)^\top\theta_h^\rho,
\qquad
\theta_h^\rho=\eta_h+
\sum_{z'}m_h(z')\bar v_{h+1}^\rho(z').
\end{equation}
At a nonsingleton block, the common reward and next-block law make this
$q$-value the same for every action in $U_h(z)$ and every state in the
block. Each state may mix these actions differently, but its state value
is still that common number. At a singleton block, blockwise constancy is
automatic. This completes the induction. Since rewards lie in $[0,1]$,
$\norm{\bar v_{h+1}^\rho}_\infty\le H-h$. Equation~\eqref{eq:abstractnorms}
therefore gives $\norm{\theta_h^\rho}_2\le R+(H-h)M$.
Every replacement policy is supported on $U$, as proved in
\cref{app:restrictedtheorem}, so the final assertion follows.
\end{proof}

The criterion restricts only aggregate transitions, not the distribution
within a destination block. It can therefore apply when the concrete
transition matrix has much larger rank than the feature dimension.
It also imposes no occupancy domination: \cref{ass:cov} remains a separate
condition. Bounds $L_\phi$ and $R+(H-1)M$ can be used as the public norm
promises without revealing the factors, abstraction, logger or support sets.

For \cref{prop:restrictedseparation}, retain the root as a singleton and
merge all second-stage states $x_i$ into one block. With the features of
\cref{app:restrictedseparation}, take
$\eta_1=(0,1/2)$, $m_1(\mathrm{second})=(2,0)$,
$\eta_2=(u,1)$ and $m_2(\mathrm{terminal})=(1,1)$.
Thus $R=\sqrt5/2$ and $M=2$ work uniformly in $u$ and $m$.
All supported terminal actions have reward mean $u$ and the same terminal
transition; the unlogged action zero has a different reward and is not
subject to this action-equivalence requirement. The criterion proves
support realizability in dimension two. The direct witnesses in
\cref{app:restrictedseparation} give \mbox{the sharper radius $L_\theta=2$.}

\subsection{Relations to standard structural assumptions}\label{app:structuralrelations}
\paragraph{Linear and low-rank MDPs.}
Taking $\zeta_h$ to be the identity reduces the factorization above to a
linear MDP in the given features \citep{jin2020provably}. Every block is a singleton, so the action
restriction disappears. The same induction then applies to every policy,
with the explicit radius $R+(H-1)M$. A low-rank transition factorization
gives this implication only when its left factor is the supplied feature
map, rewards lie in that span, and the factor norms are controlled.
Rank alone gives none of these requirements. For example, at $H=1$ a
constant scalar feature and two different action reward means fail even
target realizability, although both actions have the same terminal
transition and the transition rank is one. Conversely, with zero rewards
and the zero scalar feature every policy value is realized with radius
zero, while transition matrices between layers may have arbitrarily high
rank. Thus replacement realizability places no dimension-only bound on
transition rank.

\paragraph{Bellman completeness.}
For a next-stage function $f$, write
$\mathcal T_h^\rho f(s,a)=r_h(s,a)+
\sum_{s'}P_h(s'\mid s,a)\sum_{a'}\rho_{h+1}(a'\mid s')f(s',a')$.
If prescribed bounded linear classes contain terminal zero and are closed
under these operators for every replacement continuation, backward induction
gives \cref{ass:real} with those class radii. Closure of the unbounded spans
alone establishes representation, without a specified common norm budget.

Closure for the target alone is insufficient. In \cref{app:endpoints},
root features are one, terminal features equal action $a\in\{0,1\}$, and
the target chooses zero at both terminal states. For any terminal linear
function $f(s,a)=a\theta$, its target backup is zero at both root actions;
the terminal reward is itself linear. Hence the target Bellman operator
preserves the feature spans (also the unit-radius classes), yet the
replacement continuation used there has root values $(0,1/2)$, which are
not representable. In the opposite direction, \cref{prop:f3} satisfies
all-policy realizability but violates even target Bellman completeness:
the distinct successor features have no action dependence, so the
nonlinear-in-current-features backup in \cref{app:f3} is a target backup.
Thus neither implication holds between target completeness and
replacement realizability in the supplied features.

\paragraph{State aggregation.}
An exact reward/transition abstraction preserves blockwise values for
policies whose action kernels are constant within each block. Replacement
weights are allowed to vary across concrete states even when $b$ and $e$
are blockwise constant. The endpoint example just used makes this issue
explicit: merge its two terminal states, whose rewards and abstract
transitions coincide action by action. Both endpoints respect this
abstraction, but switching to the target at only one terminal state produces
the unequal root values. Ordinary aggregation therefore does not guarantee
the needed representation. The action-equivalence condition in
\cref{prop:structure} ensures that these state-dependent choices cannot
change the blockwise value.

\paragraph{Bellman rank.}
Bellman rank factors averaged Bellman errors over a chosen function class
and roll-in policy class \citep[Definition~5]{jiang2017contextual}. This differs
from representing each replacement policy's action values at every pair.
To make the distinction precise, let $\pi_f$ be the greedy policy of a
bounded candidate $f$, and let $g_h^f(s)$ be its expected Bellman residual
at state $s$ when actions at stages $h,h+1$ follow $\pi_f$. Then
\[
\mathcal E_h(f,f')=\sum_{s\in\cS_h}d_h^{\pi_{f'}}(s)g_h^f(s).
\]
The endpoint counterexample has at most two states per layer. This factors
every stagewise error matrix through two coordinates, so its Bellman rank
is at most two. For candidates in $[0,1]$, the state-distribution factor has
norm at most one and the residual factor at most $2\sqrt2$, satisfying the
norm requirement as well. This is the statewise argument underlying
\citet[Proposition~1]{jiang2017contextual}. It applies, in particular, to
the bounded scalar-feature candidate class in the example, yet those
features fail replacement realizability. Small Bellman rank alone thus
does not imply \cref{ass:real}. We assert no reverse rank bound without
fixing the candidate and roll-in classes.

\subsection{Full-support extrapolation}\label{app:restrictedboundary}
\begin{proposition}[Full-support extrapolation]\label{prop:fullsupport}
If $b_h(a\mid s)\ge p>0$ at every valid decision pair, \cref{ass:real}
implies that every stochastic memoryless policy has a realizing parameter
at stage $h$ of norm at most $L_\theta(4/p-1)^{H-h}$.
\end{proposition}
We prove \cref{prop:fullsupport}. Suppose $b_h(a\mid s)\ge p>0$ at every
valid decision pair. Normalization of any logger action kernel implies
$p\le1$. Let $t=p/2$, $\rho^0=(b+e)/2$ and
$\rho^1=(1-t)\rho^0+t\pi$ for an arbitrary stochastic policy $\pi$.
The midpoint is a replacement policy with constant weight $1/2$.
For the tilted policy use
\[
\lambda_h(s,a)=\frac12-t\frac{\pi_h(a\mid s)-\rho_h^0(a\mid s)}{b_h(a\mid s)}.
\]
At valid pairs, $|\pi_h-\rho_h^0|\le1$ and $t/b_h\le1/2$, so these weights
lie in $[0,1]$. Summing gives $\sum_a b_h(a\mid s)\lambda_h(s,a)=1/2$.
Equation~\eqref{eq:replacementclass} therefore equals
\[
b_h(a'\mid s)/2+t[\pi_h(a'\mid s)-\rho_h^0(a'\mid s)]
 +e_h(a'\mid s)/2=(1-t)\rho_h^0(a'\mid s)+t\pi_h(a'\mid s).
\]
Weights outside valid decision layers can be set to zero. The resulting
replacement kernels agree with the tilted kernels wherever an MDP trajectory
can use them, which suffices for \mbox{every valid-layer action value.}

At each future stage,
$\pi=t^{-1}\rho^1-(1-t)t^{-1}\rho^0$ with coefficients summing to one.
Action values at stage $h$ are separately affine in each of the later stage
kernels: Bellman expansion visits each time index once, and its path weights
are products of these kernels. This identity also follows by induction on the
remaining horizon, distributing a signed combination through the action sum
and retaining the reward term because the coefficients sum to one.
Expanding all $H-h$ future stages expresses $q_h^\pi$ as a signed sum of
$2^{H-h}$ action values of stage splices of $\rho^0,\rho^1$.
Each splice belongs to $\mathcal R(b,e)$. The sum of absolute coefficients is
\[
\left(t^{-1}+(1-t)t^{-1}\right)^{H-h}=(4/p-1)^{H-h}.
\]
Take the same signed sum of their realizing parameters and apply the triangle
inequality. This proves the stagewise radius and the uniform bound
$L_\theta(4/p-1)^{H-1}$, with no state-count factor.
Conversely, all-policy realizability implies replacement realizability.
Thus with finite spaces and full support, the two exact representation
requirements agree when no fixed parameter budget is stipulated. The displayed
conversion bound need not preserve the original budget and is not claimed sharp.

For the support condition of \cref{cor:supportreal}, full logger support makes
$U$ equal to the entire action set on valid layers. Its realizability requirement
therefore equals all-policy realizability with the \emph{same} norm budget.
Kernels outside valid layers can be replaced by $b$ without changing a queried
action value, so no positivity assumption is needed at invalid indices.

\subsection{A norm separation despite full support}\label{app:normboundary}
For $0<\gamma\le1/2$, take $H=2$, actions zero and one, and root actions
leading respectively to second-stage states $x,y$. Root reward is zero.
Set $c=1/4$ and let every terminal reward mean be $c$ except action one at $x$,
which pays one. The target always chooses zero. The logger is uniform at the
root and chooses terminal action one with probability $\gamma$ at both states.
It has full support, with every valid action probability at least $\gamma$.
The target ratios are two at the root and $2/(1-\gamma)$ at $(x,0)$,
so $C_e=2/(1-\gamma)\le4$ exactly.

Choose
\[
\phi_1(s_1,0)=(c,\gamma(1-c)),\quad \phi_1(s_1,1)=(c,0),\qquad
\phi_2(s,a)=(r_2(s,a),0).
\]
Their norms are at most one. A replacement policy's probability $z$ of action
one at $x$ lies in $[0,\gamma]$, since replacing a logger action by the target
can only remove that action. Its witnesses are
$\theta_1=(1,z/\gamma)$ and $\theta_2=(1,0)$, with norms at most $\sqrt2$.
In contrast, a policy choosing action one at $x$ has root values $(1,c)$.
The second root action forces the first parameter coordinate to be one;
the first then forces the second coordinate to be $1/\gamma$.
Every realizing parameter has norm at least $1/\gamma$, unbounded as
$\gamma\downarrow0$. For example, $\gamma=1/4$ already separates the common
budget $\sqrt2$. This example separates norm requirements. Since the sample
upper bound depends only logarithmically on the parameter budget, this norm
gap does not imply a comparable sample-complexity gap or \mbox{a statistical lower bound.}

\subsection{Endpoint realization is insufficient}\label{app:endpoints}
\begin{proposition}[Two policy-quantifier boundary tests]\label{prop:endpoints}
Realizing only the logger and target does not imply replacement realizability,
even with $H=2$, $d=1$, unit norms and $C_e=2$. In contrast, realizing every
deterministic memoryless policy with a common norm bound is equivalent to
realizing every stochastic memoryless policy with that same bound.
The latter equivalence also holds for policies supported on $U$.
\end{proposition}
For the first assertion of \cref{prop:endpoints}, use the same binary root
transitions, zero root reward, and terminal reward equal to the action in
$\{0,1\}$. Let the scalar feature be one at the root and equal to the reward
at the terminal stage. Both logger and target are uniform at the root.
At each terminal state the logger is uniform, while the target chooses zero.
The logger's root action value is $1/2$ and the target's is zero, independent
of the current action; their terminal action values equal the common feature.
Both are realized with parameter norm at most one, and the feature norm is
at most one. The target/logger ratio is one at the root and two at each
occupied terminal pair, so $C_e=2$.

The replacement policy using the target at $x$ and the logger at $y$ has root
action values $(0,1/2)$. Identical scalar root features cannot represent them
with any common parameter. Thus the endpoint assumption fails to imply the
one used in our proof. This is a counterexample to an implication, not a
claim of statistical impossibility under endpoint realizability alone.

\subsection{Deterministic and stochastic policy quantifiers}\label{app:deterministic}
For a stochastic policy $\pi$, independently sample an action at every
stage/state according to $\pi_h(\cdot\mid s)$. This gives a distribution on
finitely many deterministic decision policies. The weight of a stage rule
$f:\cS_h\to\cA$ is $\prod_{s\in\cS_h}\pi_h(f(s)\mid s)$; these weights
are nonnegative, sum to one, and have action marginal $\pi_h(a\mid s)$.
A path in the layered model visits each stage once, so averaging its probability
under the sampled deterministic policy gives its probability under $\pi$.
The current action in $q_h$ is fixed, and the same identity applies to every
future path and reward. Hence $q_h^\pi$ is the corresponding convex combination
of the deterministic-policy action values, simultaneously at every valid
current pair. The Lean proof establishes this identity stage by stage using
single-stage affinity, rather than assuming a value-mixture representation.

Take the same convex combination of the realizing parameters. Linearity is
preserved and its norm is at most the common budget $L_\theta$ by convexity.
The reverse implication follows because deterministic policies are stochastic
policies. For policies supported on $U$, every deterministic component of
nonzero weight is also supported on $U$; zero-weight components require no
witness. The argument therefore proves both equivalences in
\cref{prop:endpoints} without increasing the norm bound.

\section{Formal correspondence and reproducibility}\label{app:formal}
\subsection{Paper-to-Lean map}\label{app:leanmap}
The development uses Lean~4.33.1 and Mathlib \texttt{v4.33.1}.
Names in \cref{tab:formal} have prefix
\texttt{CoverageFrontier}; most statistical declarations are
\mbox{in its \texttt{SafeAdvantage} namespace.}

\begin{table}[htbp]
\centering\tablecaptionlayout
\caption{\textbf{Formal proof interfaces for the linear-dimension theorem.}
All probability and policy invariants are derived inside the final endpoint.}
\label{tab:formal}
\begingroup\tablelayout
\begin{tabularx}{\linewidth}{@{}L{.28\linewidth}Y@{}}
\toprule
\textbf{Paper component} & \textbf{Module and declaration} \\
\midrule
Population policy classes & \texttt{RestrictedRealizability}:\newline \texttt{InReplacement}, \texttt{MDP.\allowbreak ReplacementRealizable} \\
Public rule & \texttt{ScalarPublic}:\newline \texttt{estimateLinearN}, \texttt{measurable\_estimateLinearN} \\
Deterministic count selection & \texttt{ScalarPublic}: \texttt{estimateLinearAtCount\_guarantee} \\
Finite-design conditioning & \texttt{FiniteDesignConcentration}: \texttt{cond\_pi}, \texttt{scalar\_fiber\_mgf} \\
Weighted scalar confidence & \texttt{ScalarPrediction}: \texttt{ScalarRidge.fixed\_design\_tail} \\
Actual-law regression & \texttt{ScalarTrajectoryRegression}: \texttt{scalar\_regression\_tail} \\
Always-valid auxiliary suffix & \texttt{ProjectedAdvantage}:\newline \texttt{projectedRun\_suffix}, \texttt{projectedRun\_inReplacement} \\
Queried output agreement & \texttt{ObservedQueryCoupling}: \texttt{coupled\_estimate} \\
Query-event probability & \texttt{ProjectedQueryProbability}: \texttt{queryCoupling\_failure} \\
Target transfer and \cref{thm:main} & \texttt{ProjectedError}: \texttt{scalar\_block\_estimate\_tail} \\
Split radius, \cref{prop:splitradius} & \texttt{SplitRidge}: \texttt{ScalarRidge.splitWidth\_le};\newline \texttt{SplitPrediction}: \texttt{ScalarRidge.fixed\_design\_split\_tail};\newline \texttt{SplitPublic}: \texttt{estimateSplitAtCount\_guarantee}, \texttt{estimateSplitN\_guarantee\_of\_replacement} \\
Zero correction, \cref{cor:zerocorrection} & \texttt{SplitEstimator}:\newline \texttt{correctionS\_eq\_zero\_of\_cap\_lt}, \texttt{correctionS\_eq\_zero\_of\_target\_cap\_lt} \\
Exact count & \texttt{ScalarSampleRate}: \texttt{linearSampleCount\_sufficient} \\
Ordinary-data guarantee & \texttt{ScalarPublic}: \texttt{estimateLinearN\_guarantee\_of\_replacement} \\
\bottomrule
\end{tabularx}\endgroup
\end{table}

The uniform endpoint is
\begin{center}
\texttt{exists\_uniform\_linear\_replacement\_trajectory\_estimator}.
\end{center}
It instantiates one total measurable function with
\texttt{SafeAdvantage.estimateLinearN}, before the compatible unknown MDP,
reward law and logger. Replacing \texttt{replacement} by \texttt{support}
or \texttt{target\_only} gives the support and all-policy specializations.
The observation type has $H+1$ states, $H$ actions and $H$ bounded reward
coordinates. A public default action fills unused coordinates in an internal
infinite-path extension; no observed decision depends on it.

The formal map is defined at every stage/state/action index; extending the
paper's features by zero outside valid layers meets this interface. Realizing
parameters are required only on valid layers. The formal recursion computes
an unused root correction, omitted in \cref{alg:ope}; both output the same
root target average. The return proof can retain the interpolated root kernel,
since its target-root action-value average is unchanged by replacing that kernel
with $e_1$. The formal union bound uses the looser query count $nH^2$, which
still fits the allocated $\delta/4$ budget. These interface choices add no
statistical premise or learner input.

\texttt{Restricted\allowbreak Separation} establishes
\cref{prop:restrictedseparation}, with branch count $m$ three above the Lean
parameter; \texttt{FamilyF3} and the all-policy endpoint give \cref{prop:f3}.
\texttt{MinimumNormFQE} proves the
two-stage population fits in \cref{app:fqe}.
The full-support, norm and endpoint results are in
\texttt{FullSupport\allowbreak Extrapolation},
\texttt{FullSupport\allowbreak NormBoundary} and
\texttt{Endpoint\allowbreak Realizability\allowbreak Boundary}, respectively.
\texttt{Deterministic\allowbreak Realizability}
proves the policy-quantifier equivalences.

\subsection{Verification scope}\label{app:artifact}
The environment audit checks all project declarations, including private
names, against the axiom allowlist \texttt{propext}, \texttt{Classical.choice},
\texttt{Quot.sound}. The theorem manifest lists hypotheses and public inputs.
The code documentation gives dependency versions and verification commands.

The certificate covers the exact-real statistical endpoint, its split-radius
refinement (\cref{prop:splitradius,cor:zerocorrection}) and the original
structural examples, including the two-stage FQE calculation in
\cref{app:fqe}. The three-stage variant, abstraction criterion, statistical
benchmarks and discounted comparisons are paper proofs. Numerical diagnostics
check finite examples below the sufficient sample threshold; they certify
neither the probability theorem nor floating-point correctness. The same
holds for the numerical study of \cref{app:numerical}.

{\rightskip=0pt plus 1.5em\relax
\Needspace{7\baselineskip}
\section{Statistical benchmarks and the remaining gap}\label{app:benchmarks}
This appendix supplies paper proofs and a version-specific literature reduction;
these statistical lower bounds are outside the Lean certificate. All examples
retain iid complete reward-inclusive trajectories from one fixed Markov logger.
They are all-policy realizable, hence also satisfy replacement realizability.
Separate hard subclasses provide separate lower \mbox{bounds, not their product.}

\subsection{Coverage, accuracy and confidence are necessary}\label{app:parametriclower}
Put $G=\max\{1,H-1\}$. For every $C\ge1$, $0<\eps\le G/8$ and
$0<\delta\le1/4$, consider common-public-input instances with $d=1$,
$L_\phi=1$, $L_\theta=G$ and target coverage exactly $C$.
Any estimator that is $\eps$-accurate with failure at most $\delta$ on every
instance in this class requires
\begin{equation}\label{eq:parametriclower}
N\ge\frac{CG^2}{256\eps^2}\log\frac1{\delta}.
\end{equation}
Since $G\ge H/2$, this is $\Omega(CH^2\eps^{-2}\log(1/\delta))$.

\proofstep{Legal complete-trajectory experiment}
The target chooses an informative root action; the logger chooses it with
probability $1/C$ and otherwise chooses a dummy action. At $H=1$, the
informative reward is Bernoulli$(p)$ and the dummy reward is zero, with the
same deterministic terminal transition. At $H\ge2$, the root reward is zero.
The informative action draws a next-state bit with probability $p$ of one;
the dummy action produces bit zero. At later layers the bit persists, every
action has the same effect, and the reward is the current bit. Both target
and logger choose a fixed action after the root. This is a finite layered
MDP under the conditional product convention: every random reward has a
deterministic next state, and every random transition has deterministic reward.

Use feature one at the informative root action, zero at the dummy, and the
state bit at later layers, independently of action. Parameters $Gp$ at the
root and $H-h+1$ at layer $h\ge2$ realize every policy with radius $G$.
The target return is $Gp$. Root coverage is exactly $C$; subsequent common
transitions preserve occupancy domination. A complete informative trajectory
contains only one random bit. Its repeated states and rewards are copies,
not further independent observations. Thus for \mbox{the two data laws}
\[
D_{\rm KL}(P_{p_-}^{\otimes N}\Vert P_{p_+}^{\otimes N})
=\frac N{C}\operatorname{kl}(p_-\Vert p_+).
\]

\proofstep{Testing bound}
Set $a=2\eps/G\le1/4$ and $p_\pm=1/2\pm a$, so the returns differ by
$4\eps$. \mbox{Since $\log(1+x)\le x$,}
\[
\operatorname{kl}(p_-\Vert p_+)
=2a\log\frac{1+2a}{1-2a}\le16a^2=64\eps^2/G^2.
\]
Thresholding an accurate estimate at $G/2$ gives a test with both errors at
most $\delta$. The log-sum inequality applied to its two decision regions
(equivalently, data processing \mbox{for relative entropy) gives}
\[
\frac{64N\eps^2}{CG^2}
\ge\operatorname{kl}(\delta\Vert1-\delta)
=(1-2\delta)\log\frac{1-\delta}{\delta}
\ge\tfrac14\log(1/\delta).
\]
For the last inequality, use $1-2\delta\ge1/2$ and
$1-\delta\ge\sqrt\delta$ when $\delta\le1/4$.
This proves \cref{eq:parametriclower}. Randomized estimators are covered by
appending an independent common \mbox{seed to both experiments.}

\subsection{The on-policy boundary}\label{app:onpolicylower}
At $C=1$, domination and equal total occupancy mass give $\nu_h^e=\nu_h^b$
at each stage, hence $J(e)=J(b)$. Averaging the logged returns, which lie in
$[0,H]$, gives failure at most $2\exp(-2N\eps^2/H^2)$ by Hoeffding's inequality.
Together with \cref{eq:parametriclower}, this matches
$\Theta(H^2\eps^{-2}\log(1/\delta))$ for the class containing the norm-$G$
examples above. No dimension factor is necessary at this boundary.
More generally, occupancy domination gives
$|J(e)-J(b)|\le H(1-1/C)$, so a dimension lower bound must restrict accuracy
below this near-on-policy bias scale or keep $C$ away from one.

\subsection{Why linear dimension is a meaningful benchmark}\label{app:dimensionlower}
For fixed $H$, sufficiently large $d$, $C\ge2$, $L_\phi=1$ and
$L_\theta=\sqrt d$, a subclass requires $\Omega(Cd/\log d)$ observations at
sufficiently small fixed accuracy and confidence $3/4$.
This follows from \citet[Theorem~5, Eq.~(28)]{ma2022bandit}.\footnote{Theorem
numbering is taken from \emph{arXiv:2101.07781v1}.}

At $H=1$, take $d$ actions, one-hot features, and the uniform target.
Target coverage is equivalent to $b(a)\ge\nu:=1/(Cd)$ for every action.
Every bounded reward vector is all-policy \mbox{realizable with parameter radius $\sqrt d$.} The source considers an unknown fixed logger and fixed sample count.
Its theorem gives a positive universal constant MSE lower bound at
$N_0=\lceil A Cd/\log d\rceil$ for a sufficiently large fixed $A$:
the conditions $\nu<\log d/N_0$, $\nu\le1/(2d)$ and
$\nu\ge c/(N_0\log d)$ hold for sufficiently large $d$, and its term
$\exp[-200\sqrt{N_0\nu\log d}]$ stays bounded below by a positive constant
$r_0$. Monotonicity extends that lower bound to smaller sample counts.

To convert MSE to fixed confidence, suppose an $n$-sample estimator succeeds
with probability $3/4$ at accuracy $\eps_0$, where $\eps_0^2\le r_0/4$.
Clip it to $[0,1]$, run it on $t$ independent blocks, and take the median.
For a fixed sufficiently large odd $t$, the median fails with probability
at most $\exp(-t/8)\le r_0/4$, so its MSE is at most $r_0/2$.
If $tn\le N_0$, this contradicts the source lower bound. Therefore
$n=\Omega(Cd/\log d)$. Appending deterministic zero-reward steps embeds
the same observation experiment at any fixed horizon, without revealing
additional information or \mbox{changing the norm budget.}

The lower bound uses a growing parameter radius, which enters our upper
bound only logarithmically. It does not establish dimension hardness with
both original norm budgets fixed at one, nor a joint $Cd/\eps^2$ lower bound.
Together with the linear-$d$ upper rate, it matches the polynomial dimension
dependence up to logarithms at fixed $H,\eps,\delta$ in the stated norm regime.
\par}

\section{Comparison with feature-dynamics coverage}\label{app:fdcomparison}
{\rightskip=0pt plus 1.5em\relax
This appendix explicitly changes to the infinite-horizon discounted model
of \citet{amortila2026unifying}, arXiv:2601.19030v1. Its data are iid tuples
$(S,A,R,S',A')$, with $(S,A)\sim\mu$, the reward and transition drawn from
the MDP, and $A'\sim e(\cdot\mid S')$. They are not \mbox{our complete-trajectory observations. Write}
\[
\nu_\gamma^e=(1-\gamma)\sum_{t\ge0}\gamma^t\nu_t^e,
\quad \phi_0=\bE_{S_0,A_0\sim e}\phi(S_0,A_0),
\quad \Sigma=\bE_{\mu}[\phi\phi^\top],
\quad \Sigma_{\rm cr}=\bE_{\mu}[\phi(S,A)\phi(S',A')^\top].
\]
Their Assumptions~1--2 require target $Q$-realizability, bounded features,
and invertibility of $\Sigma$ and $A=\Sigma-\gamma\Sigma_{\rm cr}$.
Theorem~1 and Eq.~(11) use the population coefficient
\begin{equation}\label{eq:fdcoefficient}
C_{\rm FD}=(1-\gamma)^2\phi_0^\top A^{-1}\Sigma A^{-\top}\phi_0.
\end{equation}
The leading directional term in their bound is dimension-free; its burn-in
and lower-order terms may depend on $d$ and $1/\sigma_{\min}(A)$.
Their Theorem~2 instead uses an empirical coefficient and an explicit
dimension factor. Stability of the compressed dynamics is a condition for
the infinite-series interpretation in their Proposition~1, not an additional
blanket assumption of Theorem~1. Their Proposition~4 recovers aggregated
concentrability for state-action abstractions; the resulting occupancy is
that of the compressed model, which need not equal the true occupancy.
All numbered references in this paragraph refer to the pinned version.\par}

\subsection{A positive bridge under target completeness}\label{app:fdbridge}
\begin{proposition}[Occupancy coverage controls feature-dynamics coverage under completeness]
\label{prop:fdbridge}
In the discounted model above, suppose $\Sigma,A$ are invertible and the
linear feature span is Bellman complete for $e$, as in Assumption~3 of
\citet{amortila2026unifying}. If $\nu_\gamma^e\le C_e\mu$ pointwise, then
\begin{equation}\label{eq:fdbridge}
C_{\rm FD}=\left\|\bE_{\nu_\gamma^e}\phi\right\|_{\Sigma^{-1}}^2
\le \bE_{\mu}\left[\left(\frac{\nu_\gamma^e}{\mu}\right)^2\right]
\le C_e.
\end{equation}
\end{proposition}
\begin{proof}
The equality is Proposition~5 of \citet{amortila2026unifying}.
Set $w=\nu_\gamma^e/\mu$ on the support of $\mu$, and zero elsewhere;
domination gives $0\le w\le C_e$ and $\bE_\mu w=1$.
Let $v=\bE_\mu[w\phi]$ \mbox{and $t=v^\top\Sigma^{-1}v$. Cauchy--Schwarz gives}
\[
t=\bE_{\mu}[w\phi^\top\Sigma^{-1}v]
\le\sqrt{\bE_{\mu} w^2}\,
\sqrt{\bE_{\mu}(\phi^\top\Sigma^{-1}v)^2}
=\sqrt{\bE_\mu w^2}\sqrt t.
\]
If $t=0$ the claim is immediate; otherwise divide by $\sqrt t$ and square.
Finally $w^2\le C_e w$ implies $\bE_\mu w^2\le C_e$.
\end{proof}
This connects the two coefficients under an additional structural
condition. It does not identify the two papers' observation protocols or
transfer their finite-sample counts between those protocols.

\subsection{A nonsingular separation without completeness}\label{app:fdseparation}
\begin{proposition}[Fixed target coverage, diverging feature-dynamics coverage]
\label{prop:fdseparation}
For every $0<p\le1/2$ and $u\in[1/4,1/2]$, there is a discounted MDP
with $\gamma=1/2$, supplied dimension $d=3$, feature and all-policy parameter
norms at most one, and normalized logger occupancy $\mu$, such that
$\nu_\gamma^e\le4\mu$ with smallest constant four, both $\Sigma,A$ are
invertible, and
\begin{equation}\label{eq:fddivergence}
C_{\rm FD}=\frac12+\frac1{4p(2-p)}.
\end{equation}
The features and target are independent of $p,u$. The compressed dynamics
are nilpotent, so this separation does not rely on spectral instability.
\end{proposition}
\begin{proof}
Use states $s,\ell,r,z$, actions $0,1$, and initial state $s$.
At $s$, action zero leads to $\ell$ and action one leads to $r$, with zero
reward. Every action at $\ell,r$ gives an independent Bernoulli reward of
mean $u$ and leads to $z$. State $z$ is absorbing with zero rewards.
The target chooses actions $1,1,0,0$ at $s,\ell,r,z$, respectively.
The logger is uniform at $s,r$, has $b(1\mid\ell)=p$, and chooses zero
at $z$. Let $\mu$ be its normalized discounted occupancy. Denote the
coordinate vectors of $\bR^3$ by $e_0,e_1,e_2$ and set
\[
\phi(s,a)=e_0,\qquad \phi(\ell,1)=e_2,\qquad
\phi(\ell,0)=\phi(r,0)=\phi(r,1)=e_1,\qquad \phi(z,a)=0.
\]
For every stochastic memoryless policy, action values are $u/2$ at $s$,
$u$ at $\ell,r$, and zero at $z$. The common realizing parameter is
$(u/2,u,u)$, of norm $3u/2\le3/4$. Thus all-policy realizability holds
globally, including the unlogged absorbing action, with fixed norm bounds.

The nonzero occupancies are
\[
\begin{array}{c|rrrrrr}
(s,a)&(s,0)&(s,1)&(\ell,0)&(\ell,1)&(r,0)&(r,1)\\ \hline
\mu(s,a)&1/4&1/4&(1-p)/8&p/8&1/16&1/16\\
\nu_\gamma^e(s,a)&0&1/2&0&0&1/4&0
\end{array}
\]
and both occupancies give mass $1/4$ to $(z,0)$. The largest target/logger
ratio is four at $(r,0)$, independent of $p,u$.
With target next actions as in their sampling protocol,
\begin{equation}\label{eq:fdmatrices}
\Sigma=\begin{pmatrix}1/2&0&0\\0&(2-p)/8&0\\0&0&p/8\end{pmatrix},
\qquad
\Sigma_{\rm cr}=\begin{pmatrix}0&1/4&1/4\\0&0&0\\0&0&0\end{pmatrix},
\qquad \phi_0=e_0.
\end{equation}
All second-step transitions have zero next feature. Root transitions
produce $e_2$ after action zero and $e_1$ after action one, explaining the
two off-diagonal cross moments. The matrix $A=\Sigma-\Sigma_{\rm cr}/2$
is upper triangular with diagonal $1/2,(2-p)/8,p/8$, hence invertible
for every $p>0$. Solving $A^\top x=e_0$ gives
\[
x=\left(2,\frac2{2-p},\frac2p\right)^\top,\qquad
C_{\rm FD}=\tfrac14x^\top\Sigma x
=\frac12+\frac1{8(2-p)}+\frac1{8p}
=\frac12+\frac1{4p(2-p)}.
\]
Moreover $B=(\Sigma^{-1}\Sigma_{\rm cr})^\top$ has only its first column
nonzero, with zero first entry, so $B^2=0$.
\end{proof}

For comparison, the true target feature mean is $(1/2,1/4,0)^\top$,
whose squared $\Sigma^{-1}$ norm is $1/2+1/[2(2-p)]$, uniformly bounded.
Compression makes the two root actions share one feature and propagates
mass into the rare $\ell$ direction even though the target takes the right
branch. Target completeness fails: a candidate with unequal $e_1,e_2$
coefficients has different target backups at the two identical root features.
All actual policy values agree in those directions, which explains why
all-policy realizability does not prevent the coefficient from diverging.

This is a separation of coverage requirements, not a statistical lower
bound, an inconsistency claim for LSTDQ, or a counterexample to their theorem.
Indeed the unknown reward mean can be estimated by pooling second-step
rewards. The finite two-step version has the same target coverage and
all-policy feature dimension, so our trajectory theorem has a count uniform
in $p$. The displayed discounted calculation itself uses their tuple model;
it makes no direct comparison between tuple and trajectory sample counts.

\subsection{Target realizability need not realize replacements}\label{app:fdreverse}
For completeness, a discounted version of \cref{app:endpoints} shows why
their realizability promise does not imply ours. Use the same four-state
transition graph as above, $\gamma=1/2$, zero root and absorbing rewards,
and deterministic reward $a$ at either second-step state. Both logger and
target are uniform at the root. At $\ell,r$, the logger is uniform and
the target chooses zero; both choose zero at $z$. Set
$\phi(s,a)=e_0$, $\phi(\ell,a)=\phi(r,a)=a e_1$, and $\phi(z,a)=0$.
The target action value is represented by $(0,1)$, with unit feature and
parameter norms. The normalized logger occupancy gives
$\Sigma=\operatorname{diag}(1/2,1/8)$ and $\Sigma_{\rm cr}=0$, so $A=\Sigma$
is invertible and $C_{\rm FD}=1/2$. Target Bellman completeness also holds:
every next target feature is zero, so every target backup equals the reward.
But the replacement policy using the target at $\ell$ and the logger at
$r$ has root action values $(0,1/4)$. Identical root features cannot
represent them. All tuples and rewards follow the same discounted sampling
convention as above. Thus neither paper's assumptions can be obtained from
the other's by merely renaming the coverage coefficient.

\section{Numerical study}\label{app:numerical}
This appendix evaluates \cref{alg:ope} and two radius rules derived from
\cref{prop:splitradius} against regression and importance-weighting
baselines. Learners receive complete trajectories, the features, the target
policy and the norm bounds. The true logger enters only the rows marked as
such. The protocols of \cref{app:regimemap,app:benchmarks-numerical} were
fixed before their test data were drawn; \cref{app:residualdecay} is a
descriptive diagnostic without a frozen protocol. The code documentation
gives seeds and commands.

\subsection{Radius rules and baselines}\label{app:rules}
All correction rules run \cref{alg:ope} and differ only in the radius.
\emph{Theorem radius}: $\beta[\bar w_h^e+w_h]$ from \cref{eq:beta}.
\emph{Split radius}: \cref{eq:splitradius} with $\tau=1$, covered by
\cref{prop:splitradius}.
The next two keep the deterministic summand of \cref{eq:splitradius} and
change the noise multiplier $\beta-H$; they are empirical rules without a
finite-sample accuracy guarantee, but \cref{cor:zerocorrection} applies to them.
\emph{Empirical variance}: the multiplier
$\widehat\sigma\sqrt{2\log(8nH^2/\delta)}$, where $\widehat\sigma$ is the
block's residual standard deviation, with $\tau=1$.
\emph{Bias floor}: the multiplier zero, so the rule shrinks only by what the
block cannot determine. We report it with cap $\tau=1$ and with $\tau=.1$,
which withholds corrections resting on fewer than about 100 effective
observations. The cap $.1$ was chosen on development models, after they
showed the loss under weak support reported in \cref{tab:sweep} and before
the models of that table were drawn; the data of
\cref{tab:regimemap,tab:benchmarks} had been inspected by then. No
parameter is tuned on test data.

The baselines are corrections without shrinkage, fitted Q evaluation (FQE)
with a minimum-norm or matched-ridge fit, and three-fold cross-fitted
weighted importance sampling (WIS) and doubly robust estimation (DR) with an
estimated logger and an FQE nuisance. We report root-mean-square error of
the target value and, for correction rules, the fraction of actual queries
whose correction leaves the interval between zero and the true continuation
advantage (a \emph{local violation}).

\subsection{A support-by-logger regime map}\label{app:regimemap}
\paragraph{Models.}
Each model has $H=4$, $d=3$, two actions and $65\,536$ states in each of two
middle layers, half on each side. The root action selects a side; middle
states stay on their side with uniform successors; the third decision leads
to a common terminal decision. Rewards are Bernoulli. The target always
takes action one and visits only the right side, where its second-decision
mean reward is larger by $.1$--$.3$. Second- and third-decision action
values equal a public feature plus the policy's terminal value, so every
policy is linearly realized with $L_\phi=1$ and $L_\theta=22$. One pair
type, the target action at the third decision on the left side, has its own
raw coordinate, and a random well-conditioned map mixes the three coordinates.

Four loggers give a two-by-two design on each model. \emph{Support}: the
special pair is logged with probability $.5$, or never. \emph{Logger}: on
the target's side the target action has propensity $.5$, or $.85$ on the
50--85\% quantile band of a public reward feature and $.15$ elsewhere.
Target coverage is $C_e=4$ under the constant logger and $13.33$ under the
band logger, with or without the special pair. The construction predicts
where particular baselines fail. With missing support, regression extrapolates to the
special pair, and the pooled second-decision fit carries the error to the
target's side for FQE and for corrections without shrinkage. With the band
logger, per-state counts cannot resolve the state space and a logistic
logger model is misspecified.

\paragraph{Protocol and results.}
We use 20 models, $N\in\{16\,384,65\,536,262\,144\}$ and ten datasets per
model, regime and budget: $2\,400$ independent datasets. Logger fits are
smoothed per-state counts and logistic models in the feature difference or
in both feature vectors. The protocol recorded 44 predictions of which
methods would be accurate (RMSE at most $.02$) or fail (at least $.05$) at
the largest budget; 43 held, the exception being count-logger WIS in regime
D at $.042$.

\begin{table}[!htbp]
\centering\small
\begin{tabular}{@{}lrrrrr@{}}
\toprule
 & A: full, & B: missing, & C: full, & D: missing, & Worst\\
Method & constant & constant & band & band & regime\\
\midrule
Algorithm 1 (theorem radius) & .6003 & .6002 & .6203 & .6202 & .6203\\
Split radius (Prop.\ A.1) & .6003 & .6002 & .6203 & .6202 & .6203\\
\addlinespace[2pt]
Empirical-variance radius & .0479 & .0474 & .0531 & .0525 & .0531\\
Bias floor, cap $\tau=1$ & .0055 & .0053 & .0055 & .0053 & .0055\\
Bias floor, cap $\tau=.1$ & .0055 & .0053 & .0055 & .0053 & .0055\\
Correction without shrinkage & .0055 & .1679 & .0055 & .1896 & .1896\\
\addlinespace[2pt]
FQE, minimum norm & .0047 & .3819 & .0044 & .4027 & .4027\\
FQE, matched ridge & .0047 & .3819 & .0044 & .4027 & .4027\\
\addlinespace[2pt]
WIS, count logger & .0137 & .0127 & .0462 & .0421 & .0462\\
DR, count logger & .0124 & .1223 & .0114 & .0120 & .1223\\
\addlinespace[2pt]
WIS, logistic (difference) & .0091 & .0090 & .1329 & .1317 & .1329\\
DR, logistic (difference) & .0052 & .0050 & .0062 & .0340 & .0340\\
WIS, logistic (features) & .0091 & .0090 & .0952 & .0594 & .0952\\
DR, logistic (features) & .0052 & .0050 & .0066 & .0523 & .0523\\
\addlinespace[2pt]
WIS, true logger & .0091 & .0090 & .0231 & .0211 & .0231\\
DR, true logger & .0052 & .0052 & .0123 & .0117 & .0123\\
\bottomrule
\end{tabular}
\caption{Target-value RMSE at $N=262\,144$ over 20 models and ten datasets per model and regime.
Support refers to one target action in a region the target does not visit; the logger's
propensity on the target's region is constant or a band function of a public feature.
The first two rows carry the finite-sample guarantee; true-logger rows use additional access.
The 95\% paired-bootstrap interval of every entry lies within $\pm18\%$ of it.}
\label{tab:regimemap}
\end{table}

\begin{figure}[!htbp]
\centering\includegraphics[width=.92\linewidth]{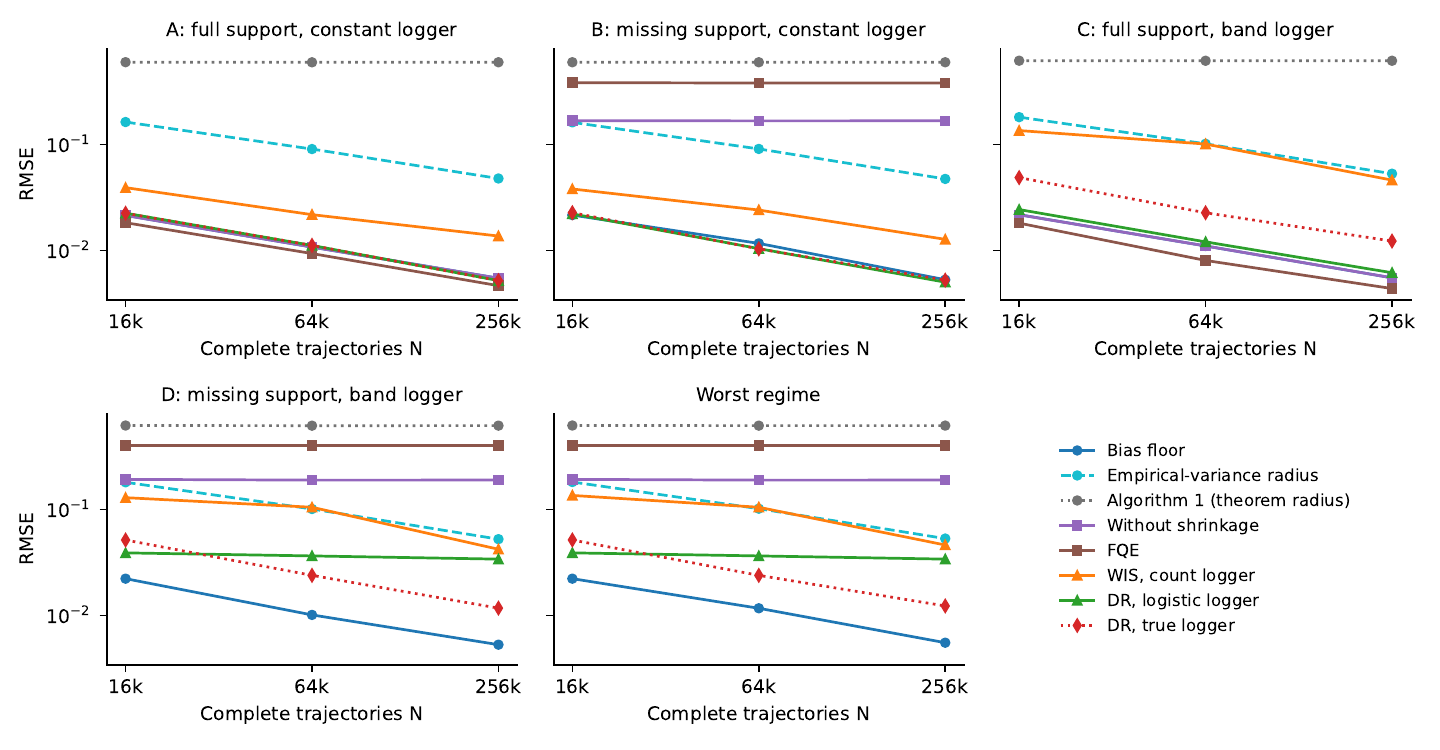}
\caption{RMSE against the number of complete trajectories in each regime of
\cref{tab:regimemap} and in the worst regime.}
\label{fig:regimemap}
\end{figure}

The bias-floor rule has RMSE $.0053$--$.0055$ in all four regimes
(\cref{tab:regimemap}, \cref{fig:regimemap}). FQE reaches $.38$--$.40$ and
corrections without shrinkage $.17$--$.19$ under missing support, and every
estimated-logger importance method has RMSE of at least $.034$ in some
regime. The bias-floor rule has the smallest worst-regime RMSE at every
budget ($.022$, $.012$, $.0055$), below DR with the true logger ($.0123$ at
the largest budget). With full support FQE is slightly more accurate
($.0047$ and $.0044$). The theorem radius and the split radius make no
correction at these budgets, which lie far below the sufficient count. At
the largest budget the empirical-variance rule has RMSE $.047$--$.053$, and
it has no local violation in any dataset; the bias-floor rule has
violations at 23\%--34\% of queries with maximum overshoot $.016$, against $1.54$
without shrinkage.
Count-logger DR degrades in regime B because reciprocals of smoothed
per-state counts inflate the importance weights, which over-corrects FQE's
biased nuisance; DR with the true logger is unaffected.

\paragraph{Weak support.}
Between logged and never logged lies the case where the special pair is
logged only a few times. A second protocol sweeps the logging probability
on 20 further models, in two batches each fixed before its data were drawn
(\cref{tab:sweep}; $5\,600$ datasets). With cap $\tau=1$ the bias-floor rule
loses accuracy when a block contains only a few such observations, reaching
$.056$ at probability $10^{-4}$, where FQE has $.13$ and corrections without
shrinkage $.074$. With $\tau=.1$ its RMSE at $N=262\,144$ stays between
$.0054$ and $.0085$ over the whole sweep, and between $.0054$ and $.0082$
under the constant logger, as predicted in the protocol and in each batch
separately. Under the band logger, the caps $.05$, $.2$ and $.3$ listed in
the protocol give the ranges $.0054$--$.0059$, $.0055$--$.020$ and
$.0055$--$.021$.

\begin{table}[!htbp]
\centering\small
\begin{tabular}{@{}lrrrrrr@{}}
\toprule
Logging & Bias floor, & Bias floor, & Empirical & Without & FQE, & DR, logistic\\
probability & $\tau=1$ & $\tau=.1$ & variance & shrinkage & min.\ norm & (difference)\\
\midrule
0 & .0055 & .0055 & .0543 & .1803 & .3804 & .0324\\
$10^{-4}$ & .0563 & .0059 & .0539 & .0741 & .1317 & .0073\\
$3\times10^{-4}$ & .0365 & .0059 & .0544 & .0400 & .0625 & .0064\\
$10^{-3}$ & .0211 & .0054 & .0542 & .0220 & .0349 & .0063\\
$3\times10^{-3}$ & .0130 & .0083 & .0542 & .0133 & .0194 & .0067\\
$10^{-2}$ & .0085 & .0085 & .0527 & .0086 & .0118 & .0062\\
$10^{-1}$ & .0057 & .0057 & .0538 & .0057 & .0054 & .0069\\
\bottomrule
\end{tabular}
\caption{Support sweep under the band logger: RMSE at $N=262\,144$ against the logger's probability
of the special pair, over 20 models not used elsewhere and ten datasets per model.
Bootstrap intervals lie within $\pm20\%$ of the entries.}
\label{tab:sweep}
\end{table}

\subsection{The three-stage example and random linear MDPs}\label{app:benchmarks-numerical}
\Cref{tab:benchmarks} reports two further families. The first is the
three-stage example of \cref{app:fqethreestage}, sampled with the unlogged
action or with logger probability $.1$ on it. The second consists of random
linear MDPs with simplex features, four actions, 64 states in each non-root
layer and a full-support logger, ten models for each $(d,H)$.

\begin{table}[!htbp]
\centering\small\setlength{\tabcolsep}{4pt}
\begin{tabular}{@{}lrrrrrrr@{}}
\toprule
 & Algorithm 1 & Empirical & Bias & Without & FQE, & WIS, & DR,\\
Setting & (theorem) & variance & floor & shrinkage & min.\ norm & count & count\\
\midrule
Three-stage, unlogged & .0720 & $<10^{-4}$ & $<10^{-4}$ & .6669 & .6669 & $<10^{-4}$ & $<10^{-4}$\\
Three-stage, support $.1$ & .0721 & $<10^{-4}$ & $<10^{-4}$ & $<10^{-4}$ & $<10^{-4}$ & $<10^{-4}$ & $<10^{-4}$\\
\addlinespace[2pt]
Random $(d,H)=(4,3)$ & .2327 & .0777 & .0083 & .0083 & .0056 & .0184 & .0124\\
Random $(d,H)=(8,3)$ & .2164 & .1117 & .0086 & .0086 & .0069 & .0178 & .0106\\
Random $(d,H)=(8,5)$ & .4330 & .3132 & .0157 & .0157 & .0099 & .0935 & .0486\\
Random $(d,H)=(16,8)$ & .6040 & .5919 & .0258 & .0259 & .0164 & .4933 & .3490\\
\bottomrule
\end{tabular}
\caption{Target-value RMSE at the largest budget: $N=3\,145\,728$ for the three-stage example
(30 datasets per setting) and $N=122\,880$ for the random linear MDPs (ten models and ten
datasets per model in each configuration). Bootstrap intervals of the random-model entries
lie within $\pm37\%$ of them.}
\label{tab:benchmarks}
\end{table}

In the three-stage example the two empirical rules are accurate with or
without support, while FQE and corrections without shrinkage have error
$.667$ when the action is unlogged. On the random linear MDPs the bias-floor
rule matches corrections without shrinkage and is within a factor
$1.2$--$1.6$ of FQE; the theorem radius is $31$--$44$ times FQE's error.
Importance weighting degrades with the horizon: at $(d,H)=(16,8)$ WIS and
DR have RMSE $.49$ and $.35$, and $.49$ and $.32$ with the true logger. All
recorded predictions for these families held. On the random models the
bias-floor rule has local violations at about half of the queries, as do
corrections without shrinkage; the empirical-variance rule has none and
remains conservative. The cap $\tau=.1$ gives the same values as $\tau=1$
in every row of \cref{tab:regimemap,tab:benchmarks}. Its cost appears when a
block is small relative to the dimension: for example, at $(d,H)=(16,8)$ it withholds
nearly all corrections at $N=7\,680$ (RMSE $.61$ against $.13$) and some at
$N=30\,720$ ($.077$ against $.057$).

\paragraph{Convergence of the theorem radius.}
On the three-stage example with the unlogged action, \cref{alg:ope} with
the theorem radius first corrects at the grid point $N=196\,608$ and then
decays at roughly the rate $N^{-1/2}$: its RMSE is $.27$, $.14$, $.072$, $.037$, $.019$,
$.0098$ and $.0050$ as $N$ grows by factors of four to $8.1\times10^{8}$,
with no local violation. It reaches error $.1$ near $N=1.6\times10^{6}$.
For this example ($H=3$, $d=2$, $B=3$, $C_e=4$, $\delta=.05$) and
$\eps=.1$, the directly verified sufficient count of \cref{app:directcount}
is $3.8\times10^{11}$ and the closed form of \cref{cor:count} is
$3.2\times10^{15}$.

\subsection{Residual of the representation assumption}\label{app:residualdecay}
To see how \cref{ass:real} behaves as the feature dimension grows, we use
ten models with $H=4$, 64 states in each non-root layer and four actions whose rewards
and transitions are a rank-four factor model mixed with a dense perturbation
of weight $\epsilon\in\{0,.05,.2\}$. Features of dimension $d$ are the
top-$d$ left singular directions of each stage matrix $[P_h\mid r_h]$,
computed from the model, as is the norm bound. For each model we take the largest least-squares
residual of $q^\rho$ over 64 replacement policies, including the logger and
target, and over 64 arbitrary policies.

Without perturbation the stage matrices have rank at most four, and the
sampled replacement residual has median $.28$ at $d=2$ and $.10$ at $d=3$
and vanishes from $d=4$. With perturbation it is $.050$ and $.21$ at $d=4$
for $\epsilon=.05$ and $.2$, and $.008$--$.011$ and $.028$--$.041$ when
$5\le d\le32$, within $.0013$ of the sampled arbitrary-policy residual. At
$N=65\,536$ and $d\ge5$ the bias-floor rule has RMSE $.015$--$.039$, FQE
$.010$--$.012$ and the theorem radius $.31$--$.33$; the largest bias-floor
value occurs at $\epsilon=.05$ and $d=32$, where corrections without
shrinkage have $.018$. These are finite samples of policies with features
computed from the model; they do not certify the assumption for all
replacement policies.

\end{document}